\pdfoutput=1
\documentclass{uber}

\usepackage{adjustbox}
\usepackage{wrapfig}
\usepackage{needspace}
\newcommand{\fitlinewidth}[1]{\adjustbox{max width=\linewidth}{#1}}
\makeatletter
\newcommand{\wrapafterheading}{\@afterindenttrue}
\makeatother

\usepackage{colortbl}
\definecolor{oursbg}{gray}{0.92}
\newcommand{\gr}[1]{\textcolor{gray}{#1}}
\usepackage{pifont}
\newcommand{\cmark}{\ding{51}}
\newcommand{\xmark}{\ding{55}}

\usepackage{xspace}
\newcommand{\ours}{DriveMoT\xspace}

\usepackage{amsfonts}

\newcommand{\va}{{\bm{a}}}
\newcommand{\vstate}{{\bm{s}}}
\newcommand{\vx}{{\bm{x}}}
\newcommand{\vy}{{\bm{y}}}
\newcommand{\vz}{{\bm{z}}}
\newcommand{\vf}{{\bm{f}}}
\newcommand{\vh}{{\bm{h}}}

\newcommand{\beps}{{\boldsymbol{\epsilon}}}

\newcommand{\mY}{{\bm{Y}}}

\newcommand{\gB}{{\mathcal{B}}}
\newcommand{\gC}{{\mathcal{C}}}
\newcommand{\gL}{{\mathcal{L}}}
\newcommand{\gN}{{\mathcal{N}}}
\newcommand{\gO}{{\mathcal{O}}}
\newcommand{\gS}{{\mathcal{S}}}

\newcommand{\E}{\mathbb{E}}
\newcommand{\R}{\mathbb{R}}

\DeclareMathOperator{\cosim}{cosim}
\DeclareMathOperator{\MSE}{MSE}
\DeclareMathOperator{\sg}{sg}

\newcommand{\vp}{{\bm{p}}}
\newcommand{\vu}{{\bm{u}}}

\newcommand{\mK}{{\bm{K}}}
\newcommand{\mQ}{{\bm{Q}}}
\newcommand{\mR}{{\bm{R}}}
\newcommand{\mV}{{\bm{V}}}

\DeclareMathOperator{\Attn}{Attn}
\DeclareMathOperator{\pool}{pool}

\crefname{section}{Sec.}{Secs.}
\Crefname{section}{Section}{Sections}
\crefname{table}{Tab.}{Tabs.}
\Crefname{table}{Table}{Tables}
\crefname{figure}{Fig.}{Figs.}
\Crefname{figure}{Fig.}{Figs.}
\crefname{equation}{Eq.}{Eqs.}
\Crefname{equation}{Eq.}{Eqs.}
\crefname{appendix}{Appendix}{Appendices}
\Crefname{appendix}{Appendix}{Appendices}
\crefname{subappendix}{Appendix}{Appendices}
\Crefname{subappendix}{Appendix}{Appendices}


\title{DriveMoT: A Mixture of Transformers with Plug-in Visual Experts for Driving World Action Modeling}

\author{Jiaming Liu$^{1\dagger}$}
\author{Xin Ye$^{1\dagger}$}
\author{Philip Jacobson$^{1}$}
\author{Sungheon Park$^{1}$}
\author{Liam Merino$^{1}$}
\author{Zhen Li$^{1}$}
\author{Yimeng Zhang$^{1}$}
\author{Burhan Yaman$^{1\ddagger}$}
\affiliation[1]{Uber AV Labs}
\contribution[\dagger]{Corresponding authors}\contribution[\ddagger]{Project Lead}
\project{\url{https://jiamingliu-jeremy.github.io/DriveMoT}}
\date{\today}

\abstract{%
Despite the promising results of world action models (WAMs) for
planning in autonomous driving, their training objectives mainly target
the generated video and trajectories.
The semantic and geometric content of their intermediate features,
which is crucial for planning, typically receives no direct supervision.
We introduce \ours, a unified framework that efficiently
incorporates additional visual supervision into planning-oriented WAMs.
Its mixture-of-transformers (MoT) backbone jointly denoises future
video latents and ego trajectories.
A plug-in visual expert explicitly supervises the future representations used for planning with the outputs of a frozen teacher,
either DINOv3 features or metric depth.
Because the backbone never reads the visual expert, such an expert is
needed only during training.
It can be omitted at inference without introducing any planning
latency. Under matched NAVSIM-only training conditions, both instantiations improve planning on NAVSIM and \mbox{NAVSIM-v2}.
On \texttt{navhard}, DriveMoT-DINO reaches 41.0 EPDMS, 7.6\% above the strongest compared driving WAM. Scaling to 1,000 additional hours of driving videos without human annotations or trajectory supervision further raises this score by 7.1\% to 43.9. Further evaluations demonstrate zero-shot planning on nuScenes and in closed-loop HUGSIM driving, as well as robust planning under visual corruptions.%
}

\begin{document}
\maketitle

\begin{figure}[tp]
  \centering
  \includegraphics[width=\linewidth]{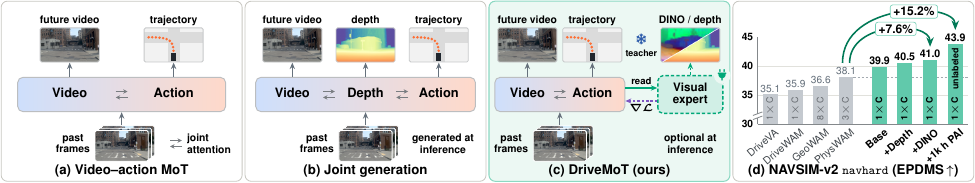}
  \caption{\textbf{Plug-in visual experts without human annotations.}
  Our visual expert only receives the future states of a video--action MoT
  and predicts the outputs of frozen teachers.
  It can therefore be removed at inference without changing the
  MoT.
  Adding 1,000\,h of PAI~\cite{pai} videos further improves planning
  (last bar).}
  \label{fig:teaser}
\end{figure}

\section{Introduction}
\label{sec:intro}

World action models (WAMs) jointly model future observations and
actions.
They have been explored in both robotics and autonomous
driving~\cite{lingbotva,cosmospolicy,dreamzero,driveva,drivewam}.
By adapting pretrained video models, driving WAMs bring knowledge of scene
dynamics to trajectory planning~\cite{drivelaw,simwam,physwam}.
Driving policies can therefore learn from the visual information in
videos, not from trajectory supervision alone.

As shown in~\cref{fig:teaser}a, current driving WAMs typically denoise
future video together with ego trajectories, using a video expert and an
action expert~\cite{driveva,drivewam,simwam,drivelaw}.
Their video and planning losses, however, are defined on the
generated outputs.
The video loss focuses on minimizing appearance errors, whereas the
planning loss covers only a few future waypoints.
These losses therefore shape the intermediate future states
indirectly.
The semantic and geometric content of these states, such as the
road layout or the surrounding agents, is crucial for planning but receives
no direct supervision. Recent work addresses this limitation with explicit scene
supervision, as in~\cref{fig:teaser}b.
These methods generate depth, geometry, or other scene targets jointly
with video and
actions~\cite{physwam,geowam,eponav2,drivedreamerpolicy,modar}, emit
perception outputs as policy tokens~\cite{perceptwam}, or supervise the
generated video with geometric foundation models~\cite{fourdwam}.
Although such work establishes the value of scene structure for
planning, most of these methods still apply the supervision to
generated outputs rather than to the intermediate future states.

In this work, we instead supervise the intermediate future states
directly, as illustrated in~\cref{fig:teaser}c, without changing the
video--action generation path.
Our approach builds on the finding that aligning the intermediate features
of a diffusion transformer with a frozen encoder improves
generation~\cite{repa}.
Related auxiliary objectives have also been explored in driving and
robotic WAMs~\cite{reworld,robustwam,geosemwam,dreamwam}.
Here, we study a visual expert that receives the future states of both the
video and action experts but can be omitted at inference.
We ask whether this design improves planning, both in-domain and
under distribution shift.

\begin{figure*}[tp]
  \centering
  \includegraphics[width=\linewidth]{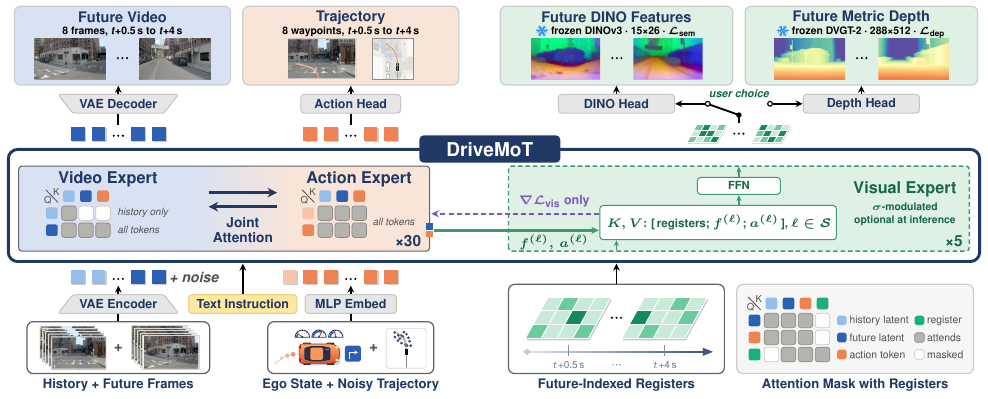}
  \caption{\textbf{DriveMoT overview.} In each MoT block, video and
  action experts interact through joint attention. A plug-in visual expert
  receives the world action states $\vf^{(\ell)}$ and $\va^{(\ell)}$ of
  the selected MoT blocks $\ell\in\gS$ through future-indexed registers. A
  prediction head maps
  the registers to the targets of a frozen teacher, either DINOv3 features
  or DVGT-2 metric depth. Since the visual expert affects the backbone only through
gradients of $\gL_{\mathrm{vis}}$, it can be omitted at inference. Light input
  tokens are clean, whereas dark ones are noisy.}
  \label{fig:overview}
\end{figure*}

We introduce \ours, a unified plug-in framework that adds
semantic or geometric supervision from frozen teachers to planning-oriented
WAMs, shown in~\cref{fig:overview}.
Its backbone, built on a pretrained video diffusion model, is a
mixture of transformers (MoT) with a video expert and an action expert.
Given camera observations, the two experts denoise future video latents
and ego trajectories together through joint attention.
A visual expert receives the future states of the two experts
through future-indexed registers.
From these states, it predicts the dense outputs of a frozen teacher on
the future frames.
The same register interface serves different teachers.
We demonstrate it with two widely used
targets~\cite{repa,robustwam,physwam,eponav2}, using DINOv3 patch
features~\cite{dinov3} for DriveMoT-DINO and metric
depth~\cite{dvgt2} for DriveMoT-Depth.
Because the backbone never reads the visual expert, the expert
introduces no input dependency and can be omitted at inference.

Since the teacher targets come from video frames alone, the visual
supervision requires no HD maps or semantic labels.
Such annotations are costly to obtain at scale, whereas driving videos are
abundant.
In a scaling study, we pretrain the~\emph{video expert} and
the~\emph{plug-in visual expert} on additional driving videos without
trajectory supervision, then train for planning on NAVSIM with trajectory
supervision.
We observe consistent planning improvements as more videos are added,
suggesting that \ours{} can \textit{scale} with driving videos without human
annotations. We also transfer it zero-shot to open-loop planning on nuScenes and
closed-loop driving in HUGSIM.
Finally, we show its robustness to visual corruptions. Our contributions are threefold:
\begin{itemize}
  \item We introduce \ours, a general and efficient plug-in
  framework that supervises the future representations of
  planning-oriented WAMs with frozen teachers.
  Its visual expert predicts dense teacher outputs from the
  intermediate future states of both the video and action experts.
  Different teachers share this expert interface.
  Because the expert shapes the backbone only through training gradients,
  it adds no latency and can be omitted at inference.
  \item We demonstrate the framework with two widely used teacher
  targets, DINOv3 patch features and metric depth, neither of which
  requires human annotations.
  Under matched data and training settings, each improves
  planning.
  The two variants achieve the best results among the compared driving WAMs
  on NAVSIM, with comparable or better zero-shot results on nuScenes and HUGSIM.
  \item We show that \ours{} is data-scalable without human
  annotations.
  Since visual world adaptation requires no direct trajectory supervision, we scale it with up to
  1,000\,h of PAI~\cite{pai} driving videos.
  Planning improves consistently, from 41.0 to 43.9 EPDMS on
  \texttt{navhard}.
  The visual expert adds a further gain with and without the additional
  videos.
\end{itemize}

\section{Related Work}
\label{sec:related}

\noindent
\textbf{End-to-end driving.}
End-to-end planners map sensor observations directly to future
trajectories~\cite{uniad,vad,transfuser}.
These planners are commonly trained with dense perception labels, such
as 3D boxes or HD maps.
Later methods improve trajectory generation or
selection~\cite{diffusiondrive,hydramdp,wote} or compress visual features
for efficient planning~\cite{drivor}.
Other planners build on pretrained vision-language models
(VLMs)~\cite{autovla,recogdrive,sgdrive}.
Video generative pretraining offers a complementary source of priors on
scene dynamics~\cite{driveva}.

\noindent
\textbf{World models and world action models.}
Generative models of driving scenes support
simulation~\cite{gaia1,vista}, data synthesis~\cite{magicdrive}, and
planning~\cite{occworld,doe1}.
Planning-oriented world models couple future prediction with decision
making~\cite{epona,pwm,drivevlaw0,drivelaw}.
A line of WAMs builds on pretrained video generative models, following
their use in robot manipulation~\cite{cosmospolicy,dreamzero,lingbotva}.
In driving, such WAMs generate future videos jointly with
trajectories~\cite{driveva,drivewam} or use video generation only as
training supervision~\cite{simwam}.
Other driving WAMs add explicit scene supervision through depth or
metric-geometry prediction~\cite{physwam,geowam,drivedreamerpolicy},
perception tokens~\cite{perceptwam}, or geometric losses on the generated
frames~\cite{fourdwam}.
In robot manipulation, ModAR~\cite{modar} generates depth and other scene
modalities before the actions.
Most of these models supervise generated outputs rather than the
intermediate future states used for planning.
An exception is EponaV2~\cite{eponav2}, an autoregressive world model
initialized from a VLM, whose depth and semantic heads decode the future
features read by its planner.
\ours{} supervises the intermediate future states of a video diffusion
WAM with a visual expert that is optional at inference.

\noindent
\textbf{Representation learning for generative models.}
Aligning the intermediate features of diffusion transformers with a
frozen pretrained encoder, as in REPA~\cite{repa}, accelerates training
and improves generation.
Later work derives the alignment target from the model
itself~\cite{sra,selfflow}.
ReWorld~\cite{reworld} studies representation objectives for
driving WAMs without an external teacher.
Robust-WAM~\cite{robustwam} aligns query tokens in the action stream of a
pretrained robot WAM with global DINOv3 embeddings of future frames.
GeoSem-WAM~\cite{geosemwam}, another robot WAM, supervises
intermediate video features through training-only dense prediction heads.
Other robot policies add auxiliary geometric or semantic
objectives~\cite{lingbotvla2,dreamwam}.
Frozen foundation models such as DINOv3~\cite{dinov3} and
DVGT-2~\cite{dvgt2} provide dense semantic or geometric targets without
human annotations.
In \ours{}, a visual expert outside the backbone predicts these
targets from the future video and action states through future-indexed
registers.
Unlike the gated residual branches of DreamWAM~\cite{dreamwam} or
the aligned queries of Robust-WAM, our expert adds no input to the
backbone in training or inference.
This design also allows driving videos without trajectory supervision
to benefit planning through visual adaptation, as our scaling study
suggests in~\cref{fig:video_pretraining}.

\section{Methods}
\label{sec:methods}

An overview of \ours{} is shown in \cref{fig:overview}.
Our video--action MoT builds on existing WAM
formulations~\cite{driveva,drivewam,simwam,drivelaw}, with design choices
tailored to our framework.
Our main contribution is the plug-in visual expert
in~\cref{sec:future_readouts}, which supervises intermediate video and action
states with dense future-frame targets without adding inference cost.

\subsection{Preliminaries}
\label{sec:preliminaries}

\noindent
\textbf{Conditional flow matching.}
We use conditional flow matching~\cite{flowmatching} for future video
prediction and trajectory planning.
A clean target $\vx_0$ is mixed with independent Gaussian noise
$\beps\sim\gN(\mathbf{0},\mathbf{I})$ at a sampled flow time $\sigma$,
\begin{equation}
  \vx_\sigma=(1-\sigma)\vx_0+\sigma\beps,
  \qquad \sigma\in[0,1].
  \label{eq:flow_path}
\end{equation}
Given the observed context $\gC$, the conditional velocity predictor
$u_\theta$ is trained by minimizing
\begin{equation}
  \gL_{\mathrm{FM}}
  =\E\!\left[w(\sigma)
    \big\|u_\theta(\vx_\sigma,\sigma;\gC)-(\beps-\vx_0)\big\|_2^2
  \right],
  \label{eq:flow_matching}
\end{equation}
where $w(\sigma)\geq0$ weights the loss at each noise level.
At inference, we start from Gaussian noise and integrate the learned
velocity field from $\sigma=1$ to $0$.

\subsection{Unified World Action Modeling}
\label{sec:joint_model}

\noindent
\textbf{Conditions and targets.}
At~driving decision time $t$, the inputs are the $N$ most recent camera frames,
the ego state $\vstate_t$, and a templated text instruction $c_t$
specifying a high-level navigation command and the current ego speed.
A frozen video VAE encodes the observed frames as $\vz^{\mathrm H}$ and
the future training clip as $\vz_0$.
The trajectory target $\va_0\in\R^{K\times3}$ contains $K=8$
waypoints, each a normalized ego pose with planar position
and heading.
With $\gC_t=(\vz^{\mathrm H},\vstate_t,c_t)$, we learn the joint
conditional model $p_\theta(\vz_0,\va_0\mid\gC_t)$.
At a shared flow time $\sigma$, the two targets are corrupted to
$\vz_\sigma$ and $\va_\sigma$, while the conditions in $\gC_t$ remain
clean.

\noindent
\textbf{Input tokenization.}
The patch embedding $P_{\mathrm v}$ of the video expert projects
each $2\times2$ latent patch to a $d_{\mathrm v}$-dimensional token, giving the
history tokens $\vh=P_{\mathrm v}(\vz^{\mathrm H})$ and the future-video
tokens $\vf=P_{\mathrm v}(\vz_\sigma)$.
The observed planar velocity $\dot\vp_t$ and each noisy waypoint of
$\va_\sigma$ are embedded into one token each by MLPs, yielding $K+1$
action tokens $\va$ of dimension $d_{\mathrm a}<d_{\mathrm v}$, whose
clean velocity prefix is not regressed.
A dedicated cross-attention branch conditions the action expert
on the ego state $\vstate_t$, and both experts cross-attend to the
instruction $c_t$.

\noindent
\textbf{Heterogeneous MoT.}
The video expert is the pretrained video diffusion transformer, and the
action expert is a narrower transformer with the same number of blocks.
In each block, the two experts keep separate projections and
feed-forward layers but attend jointly in a
shared head space.
In the joint self-attention mask, the history
tokens $\vh$ attend only to history tokens, whereas the future video tokens $\vf$
and action tokens $\va$ attend to all tokens of both experts.
The history tokens $\vh$ thus do not depend on $\vf$ or $\va$.
Since their flow time is also fixed at zero, we compute the history
keys and values once per decision, reusing them across all denoising
steps.

\noindent
\textbf{Joint velocity prediction.}
Output heads on the
future-video tokens $\vf$ and the $K$ waypoint tokens of $\va$ predict
both velocities
$(\widehat{\vu}_{\mathrm v},\widehat{\vu}_{\mathrm a})
=u_\theta(\vz_\sigma,\va_\sigma,\sigma;\gC_t)$,
where $\theta=(\theta_{\mathrm v},\theta_{\mathrm a})$ collects the parameters of both
experts. Each stream follows \cref{eq:flow_matching} with independent
noise, denoting $\beps_{\mathrm v}$ for the video and $\beps_{\mathrm a}$ for the
trajectory.
The video loss $\gL_{\mathrm{FM,v}}$ regresses $\widehat{\vu}_{\mathrm v}$
onto $\beps_{\mathrm v}-\vz_0$, whereas the planning loss
$\gL_{\mathrm{FM,a}}$ regresses $\widehat{\vu}_{\mathrm a}$ onto
$\beps_{\mathrm a}-\va_0$.
Both losses average the squared error over the predicted future entries.

\noindent
\textbf{World action coupling.}
Through joint attention with the video DiT in every block, the
action tokens $\va$ attend to the future-video tokens $\vf$.
Each trajectory update is therefore conditioned on the future video
$\vz_\sigma$ being generated at the same flow time $\sigma$.
The squared-error loss $\gL_{\mathrm{FM,a}}$ is
minimized over all predictors by the conditional mean as
\begin{equation}
  \widehat{\vu}_{\mathrm a}^{\star}
  =\E[\beps_{\mathrm a}-\va_0\mid\vz_\sigma,\va_\sigma,\sigma,\gC_t].
  \label{eq:conditional_action_velocity}
\end{equation}

\subsection{Learning Future Visual Representations}
\label{sec:future_readouts}

The visual expert supervises intermediate future states by
predicting frozen-teacher targets~\cite{repa,robustwam}, without changing
the inputs or outputs of the video and action experts.
The teacher targets come from video frames and require neither
trajectory labels nor manual scene annotations.
The expert interface is shared across teachers, whereas the targets,
prediction head, and loss are teacher-specific.
We demonstrate the interface with two widely used targets, semantic
features for representation alignment~\cite{repa,robustwam} and depth
for geometric supervision~\cite{physwam,eponav2,drivedreamerpolicy}.

\noindent
\textbf{Future-indexed registers.}
In our implementation, the VAE compresses eight future frames into
the two latent frames of $\vz_0$, whereas visual expert supervision covers
all eight frames.
The visual expert therefore keeps its own learnable registers
$\mR^{(0)}$, one per future frame and spatial location, without changing
the pretrained video tokenization $P_{\mathrm v}$.
For expert $k\in\{\mathrm{sem},\mathrm{dep}\}$ with parameters
$\phi_k$, the teacher targets $\mY_k$ and the predictions
$\widehat{\mY}_k$ are
\begin{equation}
  \begin{aligned}
    \mY_k&=\sg\big(T_k(\gO_{\mathrm{target}})\big),\\
    \widehat{\mY}_k
      &=R_{\phi_k}(\{\vf^{(\ell)},\va^{(\ell)}\}_{\ell\in\gS},\sigma),
  \end{aligned}
  \label{eq:readout_interface}
\end{equation}
where $T_k$ applies the frozen teacher to the recorded
training frames $\gO_{\mathrm{target}}$ and converts the future-frame outputs into
targets, while $\sg$ stops gradients.
The expert $R_{\phi_k}$ reads the future-video states $\vf^{(\ell)}$ and
the action states $\va^{(\ell)}$ after each selected backbone block
$\ell\in\gS$.
As in \mbox{Q-Former}~\cite{blip2} and Perceiver~IO~\cite{perceiverio},
its $j$-th block uses the registers as queries to read the
features of the $j$-th selected block $\ell_j\in\gS$.
Omitting the $\sigma$-dependent modulation and the feed-forward layer,
the update is denoted as
\begin{equation}
  \begin{aligned}
    \mR^{(j)}&=\mR^{(j-1)}+\Attn(\mQ,\mK,\mV),\\
    \mK&=[\mK_{\mathrm r};\mK_{\mathrm F};\mK_{\mathrm A}],\quad
    \mV=[\mV_{\mathrm r};\mV_{\mathrm F};\mV_{\mathrm A}],
  \end{aligned}
  \label{eq:register_update}
\end{equation}
where $[\cdot;\cdot]$ concatenates tokens, and the queries $\mQ$ of
the multi-head attention $\Attn$ are projected from $\mR^{(j-1)}$.
The sources $s\in\{\mathrm r,\mathrm F,\mathrm A\}$ are the registers,
$\vf^{(\ell_j)}$, or $\va^{(\ell_j)}$, each with its own projections to
the keys $\mK_s$ and values $\mV_s$.
The action source is used whenever the action expert is
present.
Then a prediction head maps the register states to $\widehat{\mY}_k$.

In \cref{eq:register_update}, the backbone features serve only as
keys and values.
The registers have no direct access to the history tokens $\vh$, while
the backbone never reads the register states $\mR^{(j)}$ or their
predictions $\widehat{\mY}_k$.
The visual expert loss still backpropagates through the selected
features $\vf^{(\ell)}$ and $\va^{(\ell)}$, $\ell\in\gS$.
It can therefore train the representations used for video prediction and planning
without adding an input dependency.
Because the interface is one-way, the trained visual expert is
optional at inference.
Register updates and gradient paths are detailed in
\cref{app:sec:future_readouts,app:sec:readout_training}.

\noindent
\textbf{Semantic instantiation.}
The semantic expert predicts the patch
features $\mY_{\mathrm{sem}}$ of a frozen DINOv3 teacher~\cite{dinov3} on
the future frames, pooled to the register grid.
Retaining patch positions preserves spatial supervision rather than
reducing each frame to one global embedding.
With the target features $\vy_{bi}$ of $\mY_{\mathrm{sem}}$ and
the predictions $\widehat{\vy}_{bi}$ for future-frame patch $i$ of sample
$b$, we minimize
\begin{equation}
  \gL_{\mathrm{sem}}
  =\frac{1}{|\gB_+|}\sum_{b\in\gB_+}
    \frac{\sum_i m_{bi}
      [1-\cosim(\widehat{\vy}_{bi},\vy_{bi})]}
         {\sum_i m_{bi}},
  \label{eq:semantic_loss}
\end{equation}
where $\gB_+$ contains the samples with valid targets under the
validity mask $m_{bi}$.

\noindent
\textbf{Geometric instantiation.}
The geometric expert decodes its multi-level register states
$\mR^{(j)}$ with a Dense Prediction Transformer (DPT) head initialized from
Depth Anything 3~\cite{depthanything3}.
DVGT-2~\cite{dvgt2} supplies the future metric-depth targets
$\mY_{\mathrm{dep}}$, with depths $d_i$ and confidences $q_i$ for each
future-frame pixel $i$.
With the predictions $\hat d_i$ bounded below by $\epsilon_d>0$ as
$\bar d_i=\max(\hat d_i,\epsilon_d)$, we minimize
\begin{equation}
  \gL_{\mathrm{dep}}
  =\E\!\left[
    \frac{\sum_i\omega_i\,\rho(\log\bar d_i-\log d_i)}
         {\sum_i\omega_i}
  \right],
  \label{eq:depth_loss}
\end{equation}
where $\rho$ is the SmoothL1 penalty.
The log residual measures relative depth error.
The weights $\omega_i$ grow with $q_i$ and vanish on invalid targets.
For the selected expert $k$, we use $\phi=\phi_k$ and
$\gL_{\mathrm{vis}}=\gL_k$.

\subsection{Training Objective}
\label{sec:readout_training}

We jointly train the three experts
$(\theta_{\mathrm v},\theta_{\mathrm a},\phi)$ while the VAE, text encoder,
and teachers remain frozen.
Our training objective, with loss weights $\lambda_{\mathrm a}$
and $\lambda_{\mathrm{vis}}$, is
\begin{equation}
  \gL_{\mathrm{total}}
  =\gL_{\mathrm{FM,v}}
   +\lambda_{\mathrm{a}}\gL_{\mathrm{FM,a}}
   +\lambda_{\mathrm{vis}}\gL_{\mathrm{vis}}.
  \label{eq:total_loss}
\end{equation}
Note that only the planning loss $\gL_{\mathrm{FM,a}}$ uses future ego
poses as supervision targets. In practice, this allows us to first adapt the video and visual experts $(\theta_{\mathrm v},\phi)$
with $\gL_{\mathrm{FM,v}}+\lambda_{\mathrm{vis}}\gL_{\mathrm{vis}}$ on
driving videos conditioned on $c_t$, without an action expert.
We then introduce the action expert and jointly optimize
$\gL_{\mathrm{total}}$ on trajectory-labeled data, as detailed in~\cref{sec:implementation}.
Through joint attention, the action expert $\theta_{\mathrm a}$ learns to
plan from the future representations shaped by these two losses.
The planning loss $\gL_{\mathrm{FM,a}}$ also adapts the video expert
$\theta_{\mathrm v}$, while $\gL_{\mathrm{FM,v}}$ and $\gL_{\mathrm{vis}}$
keep supervising its future representations.
This schedule lets additional driving videos without trajectory
supervision contribute to the
future representations used for planning.

\begin{table*}[t]
\centering
\setlength{\tabcolsep}{7.68pt}
\renewcommand{\arraystretch}{0.9}
\fitlinewidth{%
\begin{tabular}{lc|ccccccccc|c}
\toprule
\textbf{Method} & \textbf{Stage} & \textbf{NC}$\uparrow$ & \textbf{DAC}$\uparrow$ & \textbf{DDC}$\uparrow$ & \textbf{TLC}$\uparrow$ & \textbf{EP}$\uparrow$ & \textbf{TTC}$\uparrow$ & \textbf{LK}$\uparrow$ & \textbf{HC}$\uparrow$ & \textbf{EC}$\uparrow$ & \textbf{EPDMS}$\uparrow$ \\
\midrule
 & S1 & 96.8 & 83.3 & 99.0 & \underline{99.6} & \underline{84.6} & 95.3 & 96.4 & 97.6 & 78.2 & \\
\multirow{-2}{*}{DriveVLA-W0~\cite{drivevlaw0}} & S2 & 76.8 & 64.3 & 79.9 & 98.3 & 89.2 & 75.0 & 46.8 & 95.8 & 53.1 & \multirow{-2}{*}{24.4} \\
\addlinespace[3pt]
 & S1 & 96.2 & 79.6 & 99.1 & \underline{99.6} & 84.1 & 95.1 & 94.2 & 97.6 & 79.1 & \\
\multirow{-2}{*}{LTF~\cite{transfuser}} & S2 & 77.8 & 70.2 & 84.3 & 98.1 & 85.1 & 75.7 & 45.4 & 95.7 & \textbf{76.0} & \multirow{-2}{*}{25.1} \\
\addlinespace[3pt]
 & S1 & 95.8 & 87.6 & 97.8 & \textbf{99.8} & 84.4 & 94.7 & 92.9 & \textbf{97.8} & 28.9 & \\
\multirow{-2}{*}{SGDrive~\cite{sgdrive}} & S2 & 79.4 & 65.4 & 79.1 & \textbf{98.9} & 88.9 & 75.3 & 42.7 & 96.4 & 29.6 & \multirow{-2}{*}{25.5} \\
\addlinespace[3pt]
 & S1 & 96.4 & 78.9 & 98.7 & \textbf{99.8} & 82.6 & 95.6 & 94.4 & 97.6 & 74.2 & \\
\multirow{-2}{*}{ReCogDrive~\cite{recogdrive}} & S2 & 80.2 & 65.0 & 82.4 & \underline{98.7} & 85.2 & 76.9 & 43.8 & \underline{96.6} & 71.8 & \multirow{-2}{*}{25.7} \\
\addlinespace[3pt]
 & S1 & 97.3 & 89.1 & 99.2 & \underline{99.6} & 84.3 & \underline{97.1} & 96.2 & \textbf{97.8} & 67.6 & \\
\multirow{-2}{*}{DriveLaW~\cite{drivelaw}} & S2 & 82.5 & 67.6 & 83.5 & 98.1 & 84.8 & 78.5 & 45.8 & 96.4 & 57.3 & \multirow{-2}{*}{30.6} \\
\addlinespace[3pt]
 & S1 & 97.2 & 91.3 & 98.4 & \textbf{99.8} & \textbf{84.8} & 95.5 & 95.5 & 97.5 & 71.4 & \\
\multirow{-2}{*}{DVGT-2~\cite{dvgt2}} & S2 & 77.8 & 73.8 & 81.3 & 98.3 & \textbf{91.5} & 73.2 & 48.0 & 83.9 & 45.1 & \multirow{-2}{*}{31.7} \\
\addlinespace[3pt]
 & S1 & 96.5 & 86.6 & 99.2 & 99.5 & 84.4 & 95.1 & 94.4 & \underline{97.7} & 76.4 & \\
\multirow{-2}{*}{LTFv6~\cite{ltfv6}} & S2 & 79.8 & 75.5 & 86.2 & 97.8 & \underline{89.5} & 76.0 & 50.0 & 95.2 & 66.7 & \multirow{-2}{*}{31.9} \\
\addlinespace[3pt]
 & S1 & \underline{97.9} & 92.8 & 99.6 & \underline{99.6} & 82.4 & \underline{97.1} & 97.4 & \textbf{97.8} & 76.3 & \\
\multirow{-2}{*}{DriveVA~\cite{driveva}} & S2 & 84.4 & 75.2 & 85.3 & 98.0 & 86.9 & 80.4 & 49.2 & 96.4 & 44.9 & \multirow{-2}{*}{35.1} \\
\addlinespace[3pt]
 & S1 & 97.2 & 92.4 & 99.7 & 99.3 & \underline{84.6} & 96.0 & \textbf{98.2} & \textbf{97.8} & \underline{80.9} & \\
\multirow{-2}{*}{DriveWAM~\cite{drivewam}} & S2 & 82.2 & 76.1 & 85.9 & 98.4 & 87.0 & 77.5 & 49.9 & 95.2 & \underline{73.0} & \multirow{-2}{*}{35.9} \\
\addlinespace[3pt]
 & S1 & 97.7 & 91.5 & 99.1 & \textbf{99.8} & 83.8 & 95.8 & 96.0 & \textbf{97.8} & 79.0 & \\
\multirow{-2}{*}{GeoWAM~\cite{geowam}} & S2 & 80.4 & 76.3 & 87.3 & \underline{98.7} & 88.9 & 76.2 & 49.9 & 94.0 & 56.0 & \multirow{-2}{*}{36.6} \\
\addlinespace[3pt]
 & S1 & \textbf{98.0} & 92.0 & 99.7 & \underline{99.6} & 83.8 & 96.2 & 97.3 & \textbf{97.8} & 71.6 & \\
\multirow{-2}{*}{SimWAM~\cite{simwam}} & S2 & 81.8 & \underline{78.6} & 87.3 & 98.4 & 86.3 & 78.6 & 49.5 & 96.3 & 69.9 & \multirow{-2}{*}{37.6} \\
\addlinespace[3pt]
 & S1 & 96.9 & 90.9 & 99.0 & \underline{99.6} & 83.8 & 95.6 & 95.8 & \textbf{97.8} & 67.6 & \\
\multirow{-2}{*}{PhysWAM~\cite{physwam}} & S2 & 83.9 & \textbf{80.2} & 87.3 & \underline{98.7} & 88.7 & \underline{81.6} & 48.9 & 95.3 & 54.4 & \multirow{-2}{*}{38.1} \\
\midrule
 & \gr{S1} & \gr{96.2} & \gr{92.4} & \gr{95.7} & \gr{99.6} & \gr{83.8} & \gr{96.0} & \gr{94.7} & \gr{96.4} & \gr{60.9} & \\
\multirow{-2}{*}{\gr{NavFormer~\cite{navsimv2}}} & \gr{S2} & \gr{85.7} & \gr{81.0} & \gr{83.5} & \gr{97.6} & \gr{90.1} & \gr{82.4} & \gr{48.2} & \gr{94.9} & \gr{48.4} & \multirow{-2}{*}{\gr{34.1}} \\
\addlinespace[3pt]
 & \gr{S1} & \gr{97.3} & \gr{90.7} & \gr{99.4} & \gr{100.0} & \gr{83.3} & \gr{97.3} & \gr{97.3} & \gr{97.6} & \gr{60.9} & \\
\multirow{-2}{*}{\gr{EponaV2~\cite{eponav2}}} & \gr{S2} & \gr{83.6} & \gr{78.0} & \gr{88.0} & \gr{98.9} & \gr{86.0} & \gr{80.3} & \gr{50.1} & \gr{96.1} & \gr{52.0} & \multirow{-2}{*}{\gr{36.1}} \\
\addlinespace[3pt]
 & \gr{S1} & \gr{97.1} & \gr{94.4} & \gr{98.8} & \gr{99.8} & \gr{83.9} & \gr{96.9} & \gr{94.7} & \gr{96.4} & \gr{66.2} & \\
\multirow{-2}{*}{\gr{RAP-DINO~\cite{rapdino}}} & \gr{S2} & \gr{83.2} & \gr{83.9} & \gr{87.4} & \gr{98.0} & \gr{86.9} & \gr{80.4} & \gr{52.3} & \gr{95.2} & \gr{52.4} & \multirow{-2}{*}{\gr{39.6}} \\
\midrule
\rowcolor{oursbg}
 & S1 & \textbf{98.0} & 95.8 & \underline{99.8} & \textbf{99.8} & 82.9 & \textbf{97.3} & 97.1 & \textbf{97.8} & \textbf{82.2} & \\
\rowcolor{oursbg}
\multirow{-2}{*}{\textbf{DriveMoT-Base (Ours)}} & S2 & \textbf{85.8} & 78.1 & \underline{88.9} & 98.4 & 83.9 & \textbf{82.1} & \textbf{52.7} & \textbf{96.7} & 56.1 & \multirow{-2}{*}{39.9} \\
\addlinespace[3pt]
\rowcolor{oursbg}
 & S1 & 97.8 & \textbf{96.7} & \textbf{99.9} & \textbf{99.8} & 84.1 & \textbf{97.3} & \underline{97.8} & 97.6 & 80.4 & \\
\rowcolor{oursbg}
\multirow{-2}{*}{\textbf{DriveMoT-Depth (Ours)}} & S2 & 83.8 & 76.8 & \textbf{89.2} & 98.4 & 85.8 & 79.7 & \underline{52.6} & 96.5 & 60.1 & \multirow{-2}{*}{\underline{40.5}} \\
\addlinespace[3pt]
\rowcolor{oursbg}
 & S1 & 97.7 & \underline{96.1} & \underline{99.8} & \textbf{99.8} & 83.7 & 97.0 & 97.4 & \textbf{97.8} & 80.7 & \\
\rowcolor{oursbg}
\multirow{-2}{*}{\textbf{DriveMoT-DINO (Ours)}} & S2 & \underline{85.5} & 78.5 & 88.4 & 98.3 & 84.6 & 81.2 & 51.4 & \textbf{96.7} & 58.9 & \multirow{-2}{*}{\textbf{41.0}} \\
\bottomrule
\end{tabular}%
}
\caption{Performance on the NAVSIM-v2 \texttt{navhard} benchmark. S1 and S2 denote the per-stage results of the official two-stage protocol, while EPDMS is the overall score. \textbf{Bold}: best; \underline{underline}: second best, ranked separately for each stage. Methods in gray use reinforcement learning (RL) or additional training data and are excluded from the ranking.}
\label{tab:main}
\end{table*}

\suppressfloats[t]

\begin{table}[t]
\centering
\setlength{\tabcolsep}{3.38pt}
\fitlinewidth{%
\begin{tabular}{ll|cccccc|cccccccccc}
\toprule
\multirow{2}{*}{\textbf{Method}} & \multirow{2}{*}{\textbf{Sensors}} & \multicolumn{6}{c|}{\textbf{NAVSIM v1}} & \multicolumn{10}{c}{\textbf{NAVSIM v2}} \\
 & & \textbf{NC}$\uparrow$ & \textbf{DAC}$\uparrow$ & \textbf{EP}$\uparrow$ & \textbf{TTC}$\uparrow$ & \textbf{C}$\uparrow$ & \textbf{PDMS}$\uparrow$ & \textbf{NC}$\uparrow$ & \textbf{DAC}$\uparrow$ & \textbf{DDC}$\uparrow$ & \textbf{TLC}$\uparrow$ & \textbf{EP}$\uparrow$ & \textbf{TTC}$\uparrow$ & \textbf{LK}$\uparrow$ & \textbf{HC}$\uparrow$ & \textbf{EC}$\uparrow$ & \textbf{EPDMS}$\uparrow$ \\
\midrule
Human Agent & -- & 100.0 & 100.0 & 87.5 & 100.0 & 99.9 & 94.8 & 100.0 & 100.0 & 99.8 & 100.0 & 87.4 & 100.0 & 100.0 & 98.1 & 90.1 & 94.5 \\
\midrule
\multicolumn{18}{l}{\textit{Traditional E2E planners}} \\
TransFuser~\cite{transfuser} & $3\times$C+L & 97.7 & 92.8 & 79.2 & 92.8 & 100.0 & 84.0 & 96.9 & 89.9 & 97.8 & 99.7 & 87.1 & 95.4 & 92.7 & 98.3 & 87.2 & 84.0 \\
DiffusionDrive~\cite{diffusiondrive} & $3\times$C+L & 98.2 & 96.2 & 82.2 & 94.7 & 100.0 & 88.1 & 98.2 & 96.2 & 99.5 & \underline{99.8} & 87.4 & 97.3 & 96.9 & \underline{98.4} & 87.7 & 88.2 \\
WoTE~\cite{wote} & $3\times$C+L & 98.5 & 96.8 & 81.9 & 94.9 & 99.9 & 88.3 & 98.5 & 96.8 & 98.8 & \underline{99.8} & 86.1 & 97.9 & 95.5 & 98.3 & 82.9 & 87.7 \\
BeyondDrive~\cite{beyonddrive} & $3\times$C & 98.4 & 97.9 & 83.7 & 95.0 & 100.0 & 89.7 & 98.4 & 97.9 & 99.5 & \underline{99.8} & 87.8 & 98.0 & 97.3 & 98.3 & 88.5 & 90.1 \\
\midrule
\multicolumn{18}{l}{\textit{VLM-based planners}} \\
ReCogDrive~\cite{recogdrive} & $3\times$C & \gr{97.9} & \gr{97.3} & \gr{87.3} & \gr{94.9} & \gr{100.0} & \gr{90.8} & \multicolumn{10}{c}{--} \\
DriveVLA-W0 (Flow-Matching)~\cite{drivevlaw0} & $1\times$C & 98.4 & 95.3 & 80.9 & 95.2 & 100.0 & 87.2 & 98.4 & 95.2 & 99.4 & \textbf{99.9} & 86.6 & 97.9 & 97.8 & 98.3 & 82.7 & 86.9 \\
DriveVLA-W0 (Query-Base)~\cite{drivevlaw0} & $1\times$C & 98.7 & \textbf{99.1} & 83.3 & 95.3 & 99.3 & 90.2 & 98.5 & \textbf{99.1} & 98.0 & 99.7 & 86.4 & 98.1 & 93.2 & 97.9 & 58.9 & 86.1 \\
SGDrive~\cite{sgdrive} & $1\times$C & 98.6 & 97.8 & \underline{85.8} & 96.2 & 100.0 & 91.1 & 98.6 & 94.3 & 99.5 & \textbf{99.9} & 86.0 & 97.9 & 96.1 & 98.3 & 85.9 & 86.2 \\
\midrule
\multicolumn{18}{l}{\textit{World-model-based planners}} \\
Epona~\cite{epona} & $1\times$C & 97.9 & 95.1 & 80.4 & 93.8 & 99.9 & 86.2 & \multicolumn{10}{c}{--} \\
PWM~\cite{pwm} & $1\times$C & 98.6 & 95.9 & 81.8 & 95.4 & 100.0 & 88.1 & 98.8 & 95.9 & 99.4 & \textbf{99.9} & 86.4 & 98.4 & 97.6 & 98.3 & 85.3 & 88.2 \\
DriveLaW~\cite{drivelaw} & $1\times$C & 99.0 & 97.1 & 81.3 & 96.7 & 100.0 & 89.1 & 98.7 & 96.9 & 99.6 & \underline{99.8} & 87.5 & 98.3 & 97.6 & \underline{98.4} & 77.4 & 88.6 \\
DriveVA~\cite{driveva} & $1\times$C & \textbf{99.2} & 97.5 & 83.5 & \underline{98.7} & 100.0 & 90.9 & \textbf{99.2} & 97.8 & \underline{99.7} & \textbf{99.9} & 86.7 & \textbf{98.8} & 98.1 & 98.3 & 83.1 & 90.2 \\
DriveWAM~\cite{drivewam} & $1\times$C & 98.3 & 98.1 & 84.3 & 95.2 & 100.0 & 90.1 & 98.3 & 98.1 & \underline{99.7} & \underline{99.8} & \underline{87.9} & 97.7 & 98.2 & 98.3 & \underline{88.9} & 90.5 \\
PhysWAM~\cite{physwam} & $3\times$C & 99.0 & 97.5 & \textbf{88.7} & 98.5 & 99.8 & 91.4 & \underline{99.0} & 97.5 & 99.3 & \underline{99.8} & \textbf{88.7} & 98.5 & 96.5 & \textbf{98.6} & \textbf{90.5} & 90.3 \\
DVGT-2~\cite{dvgt2} & $8\times$C & 98.7 & 97.9 & 84.3 & 95.8 & 100.0 & 90.3 & 98.7 & 97.9 & \underline{99.7} & \textbf{99.9} & \underline{87.9} & 98.0 & 98.2 & 98.2 & 77.0 & 89.6 \\
GeoWAM~\cite{geowam} & $8\times$C & \multicolumn{6}{c|}{--} & 98.7 & 97.7 & \underline{99.7} & \textbf{99.9} & 87.0 & 98.1 & 97.9 & 98.3 & 86.8 & 90.2 \\
DriveDreamer-Policy~\cite{drivedreamerpolicy} & $3\times$C & 98.4 & 97.1 & 83.5 & 95.1 & 100.0 & 89.2 & 98.4 & 97.1 & 99.5 & \textbf{99.9} & \underline{87.9} & 97.7 & 97.6 & 98.3 & 79.4 & 88.7 \\
4D-WAM~\cite{fourdwam} & $1\times$C & \underline{99.1} & 97.9 & 84.6 & 96.6 & 100.0 & 90.9 & \multicolumn{9}{c}{--} & 90.6 \\
SimWAM~\cite{simwam} & $1\times$C & \gr{98.5} & \gr{99.1} & \gr{86.5} & \gr{96.1} & \gr{99.8} & \gr{91.9} & 98.6 & 98.0 & \underline{99.7} & \textbf{99.9} & 87.5 & 98.4 & 97.9 & 98.3 & 84.4 & 90.2 \\
\gr{EponaV2~\cite{eponav2}} & \gr{$1\times$C} & \multicolumn{6}{c|}{\gr{--}} & \gr{98.5} & \gr{97.4} & \gr{99.5} & \gr{99.9} & \gr{87.9} & \gr{98.1} & \gr{97.7} & \gr{98.2} & \gr{77.4} & \gr{88.9} \\
\midrule
\rowcolor{oursbg}
\textbf{DriveMoT-Base (Ours)} & $1\times$C & 99.0 & 98.3 & 83.8 & \underline{98.7} & 100.0 & 91.5 & \underline{99.0} & 98.3 & \textbf{99.8} & \textbf{99.9} & 86.7 & \underline{98.7} & \textbf{98.4} & 98.3 & 86.6 & 90.9 \\
\rowcolor{oursbg}
\textbf{DriveMoT-Depth (Ours)} & $1\times$C & \textbf{99.2} & 98.5 & 84.9 & \textbf{98.8} & 100.0 & \textbf{92.2} & 98.7 & \underline{98.7} & \textbf{99.8} & \textbf{99.9} & 87.5 & 98.5 & \underline{98.3} & 98.3 & 86.8 & \underline{91.3} \\
\rowcolor{oursbg}
\textbf{DriveMoT-DINO (Ours)} & $1\times$C & 98.8 & \underline{98.8} & 84.8 & 98.5 & 100.0 & \underline{92.1} & 98.9 & 98.6 & \textbf{99.8} & \textbf{99.9} & 87.2 & \underline{98.7} & \textbf{98.4} & 98.3 & 87.0 & \textbf{91.4} \\
\bottomrule
\end{tabular}%
}
\caption{Performance on the NAVSIM \texttt{navtest} split under the NAVSIM-v1 (PDMS) and NAVSIM-v2 (EPDMS) metrics, with their sub-metrics as defined in \cref{app:sec:datasets}. C denotes camera and L denotes LiDAR, and -- marks results that are not available. \textbf{Bold}: best; \underline{underline}: second best. Results in gray use RL and are excluded from the ranking.}
\label{tab:navtest}
\end{table}

\begin{figure*}[t]
  \centering
  \includegraphics[width=\linewidth]{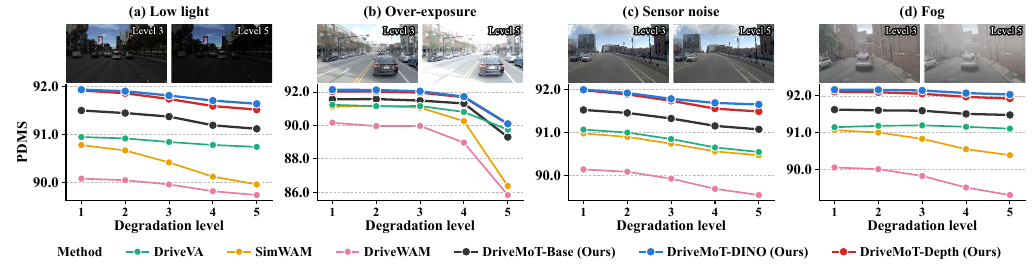}
  \caption{\textbf{Robustness to visual corruptions.}
  PDMS ($\uparrow$) under low light, over-exposure, sensor noise, and fog
  at degradation levels 1--5. Example images show each corruption at levels~3 and~5.
  Both DriveMoT variants stay above all three baselines at every
  degradation level.}
  \label{fig:corruption_robustness}
\end{figure*}

\section{Experiments}
\label{sec:experiments}

\subsection{Datasets}
\label{sec:datasets}

NAVSIM~\cite{navsim} contains real-world driving logs, with 103k samples
in \texttt{navtrain} and 12k in \texttt{navtest}.
We evaluate on the two-stage \texttt{navhard} split of
NAVSIM-v2~\cite{navsimv2} with EPDMS.
We write S1 and S2 for its per-stage scores.
On \texttt{navtest}, we report PDMS from NAVSIM-v1 as well as EPDMS
from NAVSIM-v2.
Unless otherwise stated, our models are trained only on
\texttt{navtrain}, following the data protocol of prior
work~\cite{driveva,drivewam,drivor}.
For zero-shot transfer, the NAVSIM-trained models are evaluated without
fine-tuning on nuScenes~\cite{nuscenes} and HUGSIM~\cite{hugsim}.
On HUGSIM, we report the released imitation-learning
model of SimWAM~\cite{simwam}, because its RL model fine-tuned on NAVSIM
with the PDMS reward performs worse.
On nuScenes, we strictly follow the zero-shot setting of
DriveVA~\cite{driveva} and report L2 error and collision rate at 1, 2,
and 3\,s on the validation split.
HUGSIM reconstructs real driving scenes as photorealistic 3D environments
for closed-loop driving.
We strictly follow the HUGSIM protocol of DrivoR~\cite{drivor}, which
corrects anomalies in the official evaluation and simulation code.
It uses the 345 scenarios of the pre-challenge test set at four difficulty
levels and reports route completion (RC) and the HUGSIM Driving Score
(HD-Score), which combines RC with NC, DAC, TTC, and comfort.
For the scaling study, videos from
PhysicalAI-Autonomous-Vehicles (PAI)~\cite{pai} are additionally used for visual world
adaptation.

\subsection{Implementation Details}
\label{sec:implementation}
The video expert is initialized from Wan2.2-TI2V-5B~\cite{wan}, and its
frozen causal VAE encodes $480\times832$ front-camera frames following~\cite{driveva}.
The action expert is a narrower transformer with the same 30 blocks.
The model predicts eight future frames and $K=8$ waypoints at 0.5\,s
intervals, and inference jointly integrates the video and trajectory
velocities with three Euler steps.
Further details are provided in \cref{app:sec:implementation}.

\begin{wrapfigure}{r}{0.5\linewidth}
\vspace{-1em}
  \centering
  \includegraphics[width=\linewidth]{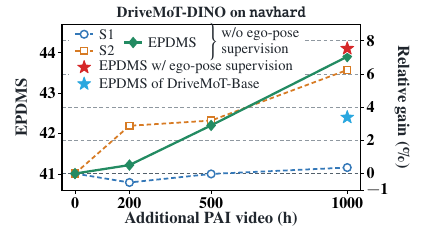}
  \caption{\textbf{Scaling visual pretraining data for downstream planning.}
  DriveMoT-DINO on \texttt{navhard}.
  Gains are relative to the 0\,h setting, which uses NAVSIM-only visual
  adaptation.
  The left axis reads the EPDMS curve and the stars in absolute EPDMS.
  Additional PAI videos are used without ego-pose supervision.
  The red star marks the 1,000\,h model that also uses their ego poses,
  and the blue star marks DriveMoT-Base at 1,000\,h.}
  \label{fig:video_pretraining}
\vspace{-1em}
\end{wrapfigure}

\noindent
\textbf{Training.}
In our preliminary runs, we observe that jointly training all three experts from the start led to slow convergence of the action expert. As a result, we optimize \cref{eq:total_loss} in two stages. The first stage, visual world adaptation, trains the video expert and the selected visual expert with
$\gL_{\mathrm{FM,v}}+\lambda_{\mathrm{vis}}\gL_{\mathrm{vis}}$ for 80k
steps, without an action expert or future ego-pose supervision.
The additional PAI videos of \cref{fig:video_pretraining} are used in
this stage, without using their trajectories as supervision
unless stated otherwise.
The second stage, world action training, introduces the action expert,
with the visual expert's action-source projections initialized to zero,
and trains all three experts with $\gL_{\mathrm{total}}$ on
trajectory-labeled data for another 50k steps.
Both stages use a global batch size of 512 and a learning rate that warms
up linearly and then stays constant.
The first stage warms up over 1k steps to $10^{-4}$, and the second stage
warms up over 2k steps to $10^{-4}$ for the video and visual experts and
to $5\times10^{-5}$ for the action expert.

\noindent
\textbf{Controlled comparisons.}
We denote the model trained without visual expert supervision as
DriveMoT-Base. For the main comparisons, DriveMoT-Base, DriveMoT-DINO, and
DriveMoT-Depth use the same \texttt{navtrain} data in both training stages.
All three variants start from the same pretrained backbone checkpoint
and use matched training budgets. Additional PAI videos are used only in the separate scaling study.

\begin{table}[tp]
\centering
\setlength{\tabcolsep}{14pt}
\fitlinewidth{%
\begin{tabular}{lc|cccc|cccc}
\toprule
\multirow{2}{*}{\textbf{Method}} & \multirow{2}{*}{\shortstack{\textbf{nuScenes}\\\textbf{Finetune}}} & \multicolumn{4}{c|}{\textbf{L2 (m)}$\downarrow$} & \multicolumn{4}{c}{\textbf{Collision (\%)}$\downarrow$} \\
 & & 1s & 2s & 3s & Avg. & 1s & 2s & 3s & Avg. \\
\midrule
ST-P3~\cite{stp3} & \cmark & 1.33 & 2.11 & 2.90 & 2.11 & 0.23 & 0.62 & 1.27 & 0.71 \\
UniAD~\cite{uniad} & \cmark & 0.48 & 0.96 & 1.65 & 1.03 & 0.05 & 0.17 & 0.71 & 0.31 \\
OccNet~\cite{occnet} & \cmark & 1.29 & 2.13 & 2.99 & 2.14 & 0.21 & 0.59 & 1.37 & 0.72 \\
OccWorld~\cite{occworld} & \cmark & 0.52 & 1.27 & 2.41 & 1.40 & 0.12 & 0.40 & 2.08 & 0.87 \\
VAD-Tiny~\cite{vad} & \cmark & 0.60 & 1.23 & 2.06 & 1.30 & 0.31 & 0.53 & 1.33 & 0.72 \\
VAD-Base~\cite{vad} & \cmark & 0.54 & 1.15 & 1.98 & 1.22 & 0.04 & 0.39 & 1.17 & 0.53 \\
GenAD~\cite{genad} & \cmark & 0.36 & 0.83 & \underline{1.55} & 0.91 & 0.06 & 0.23 & 1.00 & 0.43 \\
Doe-1~\cite{doe1} & \cmark & 0.50 & 1.18 & 2.11 & 1.26 & 0.04 & 0.37 & 1.19 & 0.53 \\
Epona~\cite{epona} & \cmark & 0.61 & 1.17 & 1.98 & 1.25 & \underline{0.01} & 0.22 & 0.85 & 0.36 \\
\midrule
DriveVLA-W0~\cite{drivevlaw0} & \xmark & 0.43 & 1.26 & 2.60 & 1.43 & 0.22 & 0.66 & 1.42 & 0.77 \\
GeoWAM~\cite{geowam} & \xmark & 0.39 & 1.16 & 2.22 & 1.26 & 0.03 & 0.06 & 0.19 & 0.09 \\
DriveVA~\cite{driveva} & \xmark & 0.33 & \textbf{0.76} & \textbf{1.43} & \textbf{0.84} & \textbf{0.00} & 0.07 & 0.12 & 0.06 \\
DriveWAM~\cite{drivewam} & \xmark & \underline{0.28} & 0.81 & 1.80 & 0.96 & \textbf{0.00} & 0.05 & 0.14 & 0.06 \\
SimWAM~\cite{simwam} & \xmark & 0.29 & 0.82 & 1.77 & 0.96 & \textbf{0.00} & 0.03 & 0.11 & \underline{0.05} \\
\midrule
\rowcolor{oursbg}
\textbf{DriveMoT-Base (Ours)} & \xmark & 0.29 & 0.83 & 1.63 & 0.92 & 0.05 & 0.03 & 0.08 & 0.06 \\
\rowcolor{oursbg}
\textbf{DriveMoT-Depth (Ours)} & \xmark & \textbf{0.27} & \underline{0.80} & 1.63 & \underline{0.90} & 0.05 & \underline{0.02} & \underline{0.07} & \underline{0.05} \\
\rowcolor{oursbg}
\textbf{DriveMoT-DINO (Ours)} & \xmark & \underline{0.28} & 0.81 & 1.62 & \underline{0.90} & 0.04 & \textbf{0.01} & \textbf{0.06} & \textbf{0.04} \\
\bottomrule
\end{tabular}%
}
\caption{Open-loop planning on nuScenes. Methods marked \xmark{} are trained on NAVSIM only and evaluated zero-shot. \textbf{Bold}: best; \underline{underline}: second best. Avg. is computed from unrounded values.}
\label{tab:nuscenes}
\end{table}

\subsection{Main Results}

\suppressfloats[t]
\begin{table}[tp]
\centering
\setlength{\tabcolsep}{10.75pt}
\fitlinewidth{%
\begin{tabular}{l|ccccc|ccccc}
\toprule
\multirow{2}{*}{\textbf{Method}} & \multicolumn{5}{c|}{\textbf{RC}$\uparrow$} & \multicolumn{5}{c}{\textbf{HD-Score}$\uparrow$} \\
 & E & M & H & X & Avg. & E & M & H & X & Avg. \\
\midrule
VAD~\cite{vad} & 51.3 & 31.1 & 25.3 & 26.5 & 31.4 & 36.3 & 9.5 & 8.0 & 11.5 & 13.4 \\
LTF~\cite{transfuser} & 67.8 & 35.1 & 26.2 & 40.5 & 38.9 & 58.9 & 18.0 & 9.8 & 25.9 & 23.7 \\
UniAD~\cite{uniad} & 78.4 & 60.5 & 33.6 & 17.8 & 45.9 & 64.9 & 45.8 & 20.6 & 6.6 & 32.7 \\
DrivoR~\cite{drivor} & 80.9 & 50.5 & 33.8 & \textbf{47.1} & 49.8 & 73.3 & 34.6 & 18.8 & \textbf{32.5} & 35.7 \\
DriveVA~\cite{driveva} & \textbf{94.2} & 79.1 & 36.9 & 38.9 & \underline{60.9} & \underline{85.3} & 66.1 & 24.2 & 26.8 & 48.8 \\
DriveWAM~\cite{drivewam} & 86.9 & 39.5 & 32.0 & \underline{42.9} & 45.2 & 80.5 & 22.1 & 14.9 & \underline{28.7} & 30.2 \\
SimWAM~\cite{simwam} & 87.5 & 46.2 & 31.4 & 42.3 & 47.4 & 80.3 & 28.3 & 16.2 & 28.1 & 32.6 \\
\midrule
\rowcolor{oursbg}
\textbf{DriveMoT-Base (Ours)} & 91.1 & 78.6 & \underline{39.2} & 38.9 & \underline{60.9} & 81.3 & 65.1 & \underline{26.1} & 26.4 & 48.3 \\
\rowcolor{oursbg}
\textbf{DriveMoT-Depth (Ours)} & 92.5 & \textbf{80.3} & \textbf{40.6} & 38.3 & \textbf{61.9} & 84.3 & \underline{66.2} & \textbf{27.4} & 26.1 & \underline{49.3} \\
\rowcolor{oursbg}
\textbf{DriveMoT-DINO (Ours)} & \underline{93.1} & \underline{80.1} & 35.2 & 39.1 & 60.8 & \textbf{85.4} & \textbf{69.7} & 24.0 & 27.4 & \textbf{50.2} \\
\bottomrule
\end{tabular}%
}
\caption{Closed-loop driving on HUGSIM. Our models are trained on NAVSIM only. We report route completion (RC) and HD-Score for each difficulty level, together with the averages over all scenarios. E/M/H/X denote easy/medium/hard/extreme.}
\label{tab:hugsim}
\end{table}

\noindent
\textbf{Planning on \texttt{navhard} and \texttt{navtest}.}
With front-camera input alone, DriveMoT achieves the best planning
performance among the compared methods on both benchmarks.
In \cref{tab:main}, DriveMoT-DINO ranks first on the two-stage
\texttt{navhard} benchmark with 41.0 EPDMS, surpassing PhysWAM
by 2.9 points, a 7.6\% relative improvement.
DriveMoT-Depth ranks second at 40.5.
In \cref{tab:navtest}, DriveMoT-Depth achieves the highest
\texttt{navtest} PDMS of 92.2, while DriveMoT-DINO achieves the highest
EPDMS of 91.4.
Under the matched data and training budgets of
\cref{sec:implementation}, both visual experts improve over
DriveMoT-Base on both benchmarks, demonstrating the benefit of
auxiliary visual supervision.

\noindent
\textbf{Zero-shot planning on nuScenes.}
Without nuScenes fine-tuning, DriveMoT-Depth attains the lowest 1\,s L2
error at 0.27\,m, while DriveMoT-DINO attains the lowest average collision
rate at 0.04\% among the methods in \cref{tab:nuscenes}.
This comparison includes methods fine-tuned on nuScenes.
Relative to DriveMoT-Base, both visual experts reduce average L2 error
from 0.92 to 0.90\,m.
The average collision rate falls from 0.06\% to 0.05\% with Depth and
0.04\% with DINO.
Visual supervision thus improves zero-shot planning over the same
backbone.

\begin{wrapfigure}{r}{0.48\linewidth}
  \centering
  \includegraphics[width=\linewidth]{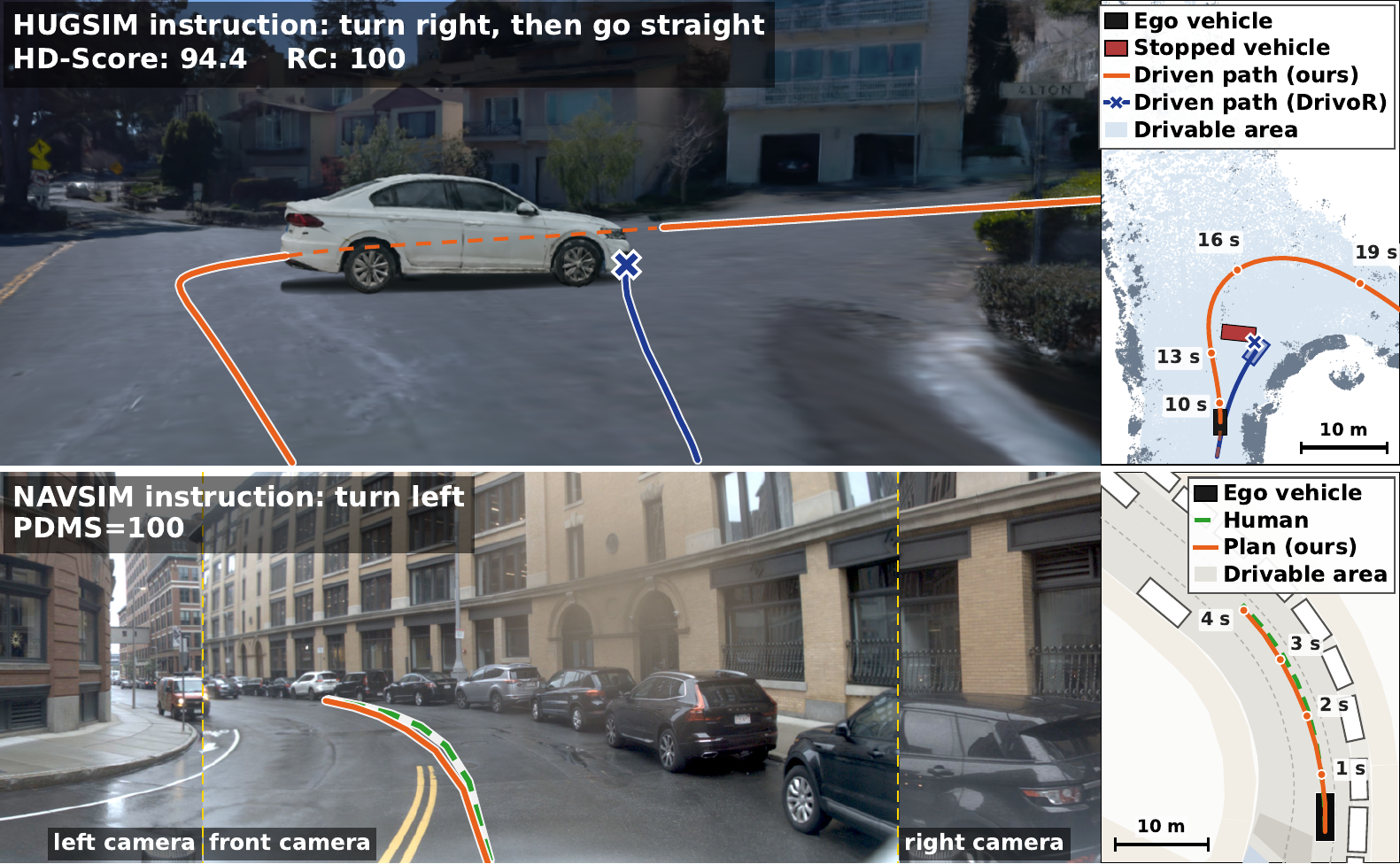}
  \caption{\textbf{Driving examples.} Top: closed-loop HUGSIM; ours passes a stopped vehicle, while baseline collides with it. Bottom: open-loop on \texttt{navtest}. Side cameras are shown only for context.}
  \label{fig:hugsim_closedloop}
\end{wrapfigure}

\noindent
\textbf{Zero-shot closed-loop driving in HUGSIM.}
In \cref{tab:hugsim}, we evaluate our NAVSIM-trained models without
HUGSIM fine-tuning.
DriveMoT-Depth improves the average HD-Score of DriveMoT-Base from
48.3 to 49.3, whereas DriveMoT-DINO improves it to 50.2.
The gains are 1.0 and 1.9 points, respectively.
These results suggest that auxiliary visual supervision also
benefits zero-shot closed-loop planning.
Overall, DriveMoT achieves average HD-Scores comparable to or
better than those of the baseline methods.

\noindent
\textbf{Robustness to visual corruptions.}
\Cref{fig:corruption_robustness} compares DriveMoT-DINO and DriveMoT-Depth
with DriveVA~\cite{driveva}, SimWAM~\cite{simwam}, and
DriveWAM~\cite{drivewam} under four corruption types at five degradation
levels. Both visual-expert variants outperform DriveMoT-Base and the three external baselines at every tested degradation level, showing that their planning gains persist under visual corruptions. Over-exposure causes the largest drop in planning performance.
From level~1 to level~5, SimWAM and DriveWAM lose more than
4 PDMS points, whereas both DriveMoT variants lose only about 2.

\noindent
\textbf{Additional scaling study.}
We vary the amount of additional PAI video used for visual world
adaptation without ego-pose supervision, then train for planning on NAVSIM. As shown in~\cref{fig:video_pretraining}, across the tested data scales, the \texttt{navhard} EPDMS of DriveMoT-DINO increases monotonically from 41.0 with NAVSIM videos alone to 43.9 with 1,000 additional hours, a 7.1\% relative improvement. The gain is concentrated in S2, which improves by 6.3\%, compared with 0.4\% for S1.
While additional videos also raise the EPDMS of DriveMoT-Base to
42.4, DriveMoT-DINO remains 1.5 points higher at this scale, indicating that visual
supervision adds to the benefit of additional videos.
A variant that also uses the PAI ego poses in the second stage reaches 44.1. Driving videos without human annotations therefore benefit planning in this study.

\begin{figure*}[tp]
  \centering
  \includegraphics[width=\linewidth]{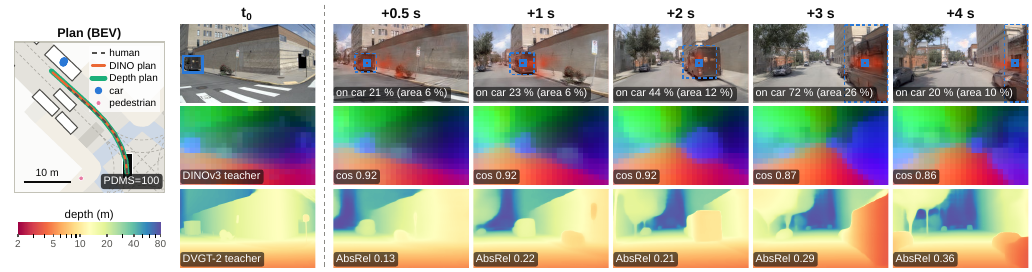}
  \caption{\textbf{Qualitative results on \texttt{navtest}.}
  A left turn past a parked van.
  Left: the plans over the map, with the human trajectory and the van's
  future positions (blue).
  Right: the observed frame at $t_0$ with its teacher outputs, followed by
  the future video generated by DriveMoT-Depth, the DINOv3 features
  predicted by DriveMoT-DINO (shown by PCA), and the depth predicted by
  DriveMoT-Depth.
  Insets give the register attention on the van, the token cosine to the
  teacher, and the AbsRel against LiDAR.}
  \label{fig:imagined_future}
\end{figure*}

\noindent
\textbf{Qualitative results.}
\Cref{fig:hugsim_closedloop} shows driving examples in HUGSIM and on
\texttt{navtest}.
To inspect the future representations beyond trajectory scores,
\cref{fig:imagined_future} shows a \texttt{navtest} left turn past a
parked van.
As the ego vehicle turns, the van moves toward the right image edge in
the video generated by DriveMoT-Depth.
The depth predicted from its future states follows this change, with an
AbsRel of 0.13--0.36 against LiDAR on the real future frames.
Given the same observed input, the separately trained DriveMoT-DINO
predicts future patch features with a token cosine of 0.86--0.92 to the
teacher.
On \texttt{navtest}, the AbsRel averages 0.161 and the token cosine
0.938, as reported in \cref{app:tab:expert_quality}.
These visual outputs are read from the models' future states, rather
than obtained by applying the teachers to the generated video.
This illustrates that the future states support dense visual
prediction at several horizons.

\subsection{Ablation Studies}

\noindent
\textbf{Number of sampling steps.}
We vary the number of Euler steps at inference to assess sensitivity to
the sampling budget in~\cref{tab:ablation_steps}.
More steps improve overall EPDMS for all three variants.
The improvement from two to three steps, however, is marginal.
At one step, either visual expert raises EPDMS from 35.5 to 37.3.
At three steps, the gains over Base are 0.6 for Depth and 1.1
for DINO.
DriveMoT-DINO with two steps reaches 40.7, exceeding the 39.9 of
DriveMoT-Base with three.

\begin{wraptable}{r}{0.48\linewidth}
\centering
\setlength{\tabcolsep}{6pt}
\fitlinewidth{%
\begin{tabular}{c|cc|cc|cc}
\toprule
\multirow{2}{*}{\textbf{Steps}} & \multicolumn{2}{c|}{\textbf{DriveMoT-Base}} & \multicolumn{2}{c|}{\textbf{DriveMoT-Depth}} & \multicolumn{2}{c}{\textbf{DriveMoT-DINO}} \\
 & PDMS & EPDMS & PDMS & EPDMS & PDMS & EPDMS \\
\midrule
1 & 88.5 & 35.5 & 89.4 & 37.3 & 89.7 & 37.3 \\
2 & 91.5 & 39.5 & 92.1 & 40.3 & 92.1 & 40.7 \\
3 & 91.5 & 39.9 & 92.2 & 40.5 & 92.1 & 41.0 \\
\bottomrule
\end{tabular}%
}
\caption{Effect of the number of sampling steps. PDMS is measured on \texttt{navtest}, and EPDMS on \texttt{navhard}.}
\label{tab:ablation_steps}

\vspace{8pt}
\setlength{\tabcolsep}{6pt}
\fitlinewidth{%
\begin{tabular}{ll|cccc}
\toprule
\textbf{Method} & \textbf{Variant} & PDMS & EPDMS & S1 & S2 \\
\midrule
\multirow{2}{*}{DriveMoT-DINO} & w/ action source & 92.1 & 41.0 & 85.6 & 47.9 \\
 & w/o action source & 91.9 & 40.4 & 85.7 & 47.2 \\
\bottomrule
\end{tabular}%
}
\caption{Effect of the action source of the visual expert. PDMS is measured on \texttt{navtest}, and EPDMS is on \texttt{navhard} as in \cref{tab:ablation_steps}.}
\label{tab:ablation_design}
\end{wraptable}
\noindent
\textbf{Action source of the visual expert.}
To assess the value of reading action states, we remove the action
source from the visual expert during the second training stage.
The expert then reads only future-video features.
For DriveMoT-DINO, this reduces \texttt{navhard} EPDMS from 41.0 to 40.4 in~\cref{tab:ablation_design}.
In evaluation, S2 falls from 47.9 to 47.2, while S1 changes from 85.6
to 85.7.
The \texttt{navtest} PDMS changes from 92.1 to 91.9.
This comparison supports reading action states in addition to
future-video states.

\noindent
\textbf{Combining visual experts.}
We train the semantic and geometric experts together to test whether
their benefits accumulate.
The combined model reaches 92.2 PDMS on \texttt{navtest} and 41.1 EPDMS
on \texttt{navhard}.
It matches the best single-expert PDMS, while improving the best
single-expert EPDMS by only 0.1.
Thus, using both teachers offers only a small additional gain under
this training setting.

\noindent
\textbf{History attention.}
For DriveMoT-Base, we replace the history mask with fully
bidirectional attention, in which the history tokens $\vh$ also attend
to $\vf$ and $\va$.
Bidirectional attention gives 91.6 PDMS on \texttt{navtest} and 40.1
EPDMS on \texttt{navhard}.
The masked default obtains 91.5 PDMS and 39.9 EPDMS, respectively.
Given the similar scores, we retain the history mask to enable
the history reuse of \cref{sec:joint_model} within each
decision, which lowers the sampling latency by 1.4$\times$, as
reported in \cref{app:tab:kv_cache}.

\section{Conclusion}
\label{sec:conclusion}

We presented \ours, a world action model for autonomous driving in which
video and action experts jointly denoise future video latents and ego
trajectories.
Most existing driving WAMs supervise only their generated outputs and
therefore do not directly constrain the scene content of the features
used for planning.
\ours{} adds a visual expert that reads these future states and predicts
semantic or geometric targets from a frozen teacher.
This supervision requires no human annotations.
Because the backbone never reads the visual expert, the expert shapes training
without adding inference cost.
Since only the planning loss of the action expert needs ego
poses, the video and visual experts can be adapted on additional driving
videos without trajectory supervision, and planning benefits from them.
Results on NAVSIM and NAVSIM-v2, together with zero-shot transfer to
nuScenes and HUGSIM, suggest that driving world models benefit
from supervising their intermediate features, not only their generated
outputs.

\noindent
\textbf{Limitations and future work.}
Following the convention in recent video WAM works, our current implementation uses only a front camera, limiting coverage of side and rear traffic.
We plan to extend the backbone and visual experts to synchronized
surround-view videos, with cross-view supervision of future states.
Combining DINO and depth supervision yields only a small additional gain.
We will study whether a learned router, as in mixture-of-experts models,
can improve upon a fixed combination of visual experts.
The router would act only during training, leaving the inference path
unchanged.
Planning is trained on logged trajectories, without closed-loop
optimization.
We will also study simulator-based fine-tuning on policy rollouts,
focusing on recovery after deviations from demonstrations while
retaining video prediction and visual supervision.

\FloatBarrier
\bibliographystyle{plainnat}
\bibliography{main}

\clearpage
\appendix
\crefalias{section}{appendix}
\crefalias{subsection}{subappendix}
\numberwithin{equation}{section}
\section{Additional Method Details}
\label{app:method_details}

This section details the transformer blocks, visual experts, training
schedule, and sampler summarized in the main paper.
Image and latent grids are written as height$\times$width.
\Cref{tab:notation} summarizes the main notation.

\begin{table}[htbp]
\centering
\footnotesize
\setlength{\tabcolsep}{3pt}
\begin{tabular}{@{}lll@{}}
\toprule
Symbol & Description & Defined in \\
\midrule
$\vx_0$, $\beps$, $\sigma$ & Clean target, Gaussian noise, flow time & \cref{eq:flow_path} \\
$t$ & Decision time & \cref{sec:joint_model} \\
$w(\sigma)$ & Weight of the flow-matching loss & \cref{eq:flow_matching} \\
$N$ & Number of observed frames & \cref{sec:joint_model} \\
$\vstate_t$, $c_t$ & Ego state, text instruction & \cref{sec:joint_model} \\
$\vz^{\mathrm H}$ & History latent of the observed frames & \cref{sec:joint_model} \\
$\vz_0$, $\vz_\sigma$ & Clean, noisy future-video latent & \cref{sec:joint_model} \\
$\va_0$, $\va_\sigma$ & Clean, noisy trajectory of $K$ waypoints & \cref{sec:joint_model} \\
$\gC_t$ & Conditions $(\vz^{\mathrm H},\vstate_t,c_t)$ & \cref{sec:joint_model} \\
$\vh$, $\vf$, $\va$ & History, future-video, action tokens & \cref{sec:joint_model} \\
$d_{\mathrm v}$, $d_{\mathrm a}$ & Video, action token dimensions & \cref{sec:joint_model} \\
$\theta_{\mathrm v}$, $\theta_{\mathrm a}$ & Video, action expert parameters & \cref{sec:joint_model} \\
$\widehat{\vu}_{\mathrm v}$, $\widehat{\vu}_{\mathrm a}$ & Predicted video, trajectory velocities & \cref{sec:joint_model} \\
$\gL_{\mathrm{FM,v}}$, $\gL_{\mathrm{FM,a}}$ & Video loss, planning loss & \cref{sec:joint_model} \\
$\gS$, $\ell$ & Selected backbone blocks, block index & \cref{eq:readout_interface} \\
$\vf^{(\ell)}$, $\va^{(\ell)}$ & Future-video, action states after block $\ell$ & \cref{eq:readout_interface} \\
$k$ & Visual expert index, $k\in\{\mathrm{sem},\mathrm{dep}\}$ & \cref{eq:readout_interface} \\
$R_{\phi_k}$, $\phi_k$ & Visual expert $k$, its parameters & \cref{eq:readout_interface} \\
$T_k$, $\mY_k$, $\widehat{\mY}_k$ & Frozen teacher, teacher targets, predictions & \cref{eq:readout_interface} \\
$\mR^{(j)}$ & Register states after expert block $j$ & \cref{eq:register_update} \\
$d_{\mathrm r}$ & Register token dimension & \cref{app:sec:future_readouts} \\
$\gL_{\mathrm{vis}}$ & Visual expert loss, $\gL_{\mathrm{sem}}$ or $\gL_{\mathrm{dep}}$ & \cref{sec:future_readouts} \\
$\lambda_{\mathrm a}$, $\lambda_{\mathrm{vis}}$ & Loss weights & \cref{eq:total_loss} \\
\bottomrule
\end{tabular}
\caption{Main notation used in the paper, with the place where each symbol is first defined.}
\label{tab:notation}
\end{table}

\subsection{Unified World Action Modeling}
\label{app:sec:joint_model}

Each paragraph below expands the paragraph of \cref{sec:joint_model}
with the same title.

\begin{table*}[tp]
\centering
\footnotesize
\setlength{\tabcolsep}{3pt}
\fitlinewidth{\begin{minipage}{1.15\textwidth}
\begin{tabular*}{\linewidth}{@{\extracolsep{\fill}}ccccc@{}}
\toprule
\multicolumn{5}{@{}l}{\textit{Inputs and targets}} \\
Observed frames & Camera & Future video & Trajectory & Instruction \\
1--5, every 0.5\,s & front, $480\times832$ & 8 frames over 4\,s & $K=8$, every 0.5\,s & umT5, $512\times4096$ \\
\midrule
\end{tabular*}
\begin{tabular*}{\linewidth}{@{\extracolsep{\fill}}ccccc@{}}
\multicolumn{5}{@{}l}{\textit{Video latents}} \\
VAE channels & Compression & Latent grid & Patch size & Tokens per latent frame \\
48 & $16\times$ spatial, $4\times$ temporal & $30\times52$ & $2\times2$ & 390 \\
\midrule
\end{tabular*}
\begin{tabular*}{\linewidth}{@{\extracolsep{\fill}}cccccc@{}}
\multicolumn{6}{@{}l}{\textit{Video--action MoT}} \\
Video expert & Blocks & Token dimension, video / action & FFN dimension, video / action & Shared attention heads & Tokens, action / ego \\
Wan2.2-TI2V-5B DiT & 30 & 3072 / 768 & 14336 / 3584 & $24\times128$ & 9 / 3 \\
\midrule
\end{tabular*}
\begin{tabular*}{\linewidth}{@{\extracolsep{\fill}}cccccccc@{}}
\multicolumn{8}{@{}l}{\textit{Visual expert, semantic / geometric}} \\
Source blocks $\gS$ & Registers & Dimension $d_{\mathrm r}$ & Attention heads & Teacher & Target & Prediction head & $\lambda_{\mathrm{vis}}$ \\
$(11,13,15,17,21)$ & 3120 & 1024 / 768 & 16 / 12 & DINOv3 / DVGT-2 & \begin{tabular}[c]{@{}c@{}}patch features, $15\times26$\\/ depth, $288\times512$\end{tabular} & MLP / DPT & 1.25 / 0.75 \\
\midrule
\end{tabular*}
\begin{tabular*}{\linewidth}{@{\extracolsep{\fill}}cccccccc@{}}
\multicolumn{8}{@{}l}{\textit{Training}} \\
Flow-time sampling & $\lambda_{\mathrm a}$ & Batch size & Steps, first / second & Warmup, first / second & LR (video, visual) & LR (action) & Schedule \\
1000 values, $\mu=5$ & 1 & 512 & 80k / 50k & 1k / 2k & $10^{-4}$ & $5\times10^{-5}$ & warmup, then constant \\
\midrule
\end{tabular*}
\begin{tabular*}{\linewidth}{@{\extracolsep{\fill}}ccc@{}}
\multicolumn{3}{@{}l}{\textit{Inference}} \\
Sampler & Flow-time grid & Classifier-free guidance \\
Euler, 3 steps & $(1,\frac{10}{11},\frac{5}{7},0)$ & not used \\
\bottomrule
\end{tabular*}
\end{minipage}}
\caption{Implementation settings. Values separated by a slash follow the order in the column or group label. The VAE, text encoder, and teachers remain frozen.}
\label{tab:hyperparams}
\end{table*}

\noindent
\textbf{Conditions and targets.}
The $N\in\{1,\dots,5\}$ observed frames consist of the current frame and
up to four past frames at intervals of 0.5\,s.
They therefore span at most 2\,s.
Similar to~\cite{driveva}, we draw $N$ at random during training.
The ego state $\vstate_t$ contains the planar velocity $\dot\vp_t$, the
planar acceleration, the four most recent ego poses, and one of four
navigation commands.
All of these quantities are expressed in the ego frame at time $t$.
The trajectory target $\va_0$ lists the $K=8$ future waypoints, spaced
0.5\,s apart over 4\,s.
We map each pose coordinate affinely to $[-1,1]$ with a fixed range.
The ranges are $[-1.57,65.17]$\,m and $[-19.68,22.32]$\,m for the two
planar coordinates, whereas the heading uses $[-1.67,1.86]$\,rad.
The frozen causal VAE of the backbone~\cite{wan} has 48 channels with
$16\times$ spatial and $4\times$ temporal compression.
It maps each $480\times832$ frame to a $30\times52$ latent grid.
As in~\cite{driveva}, it encodes the observed frames into the
history latent $\vz^{\mathrm H}$.
For the target, the current frame and the eight future frames form one
causal clip.
We discard the first latent frame of this clip, which encodes the current
frame alone.
The remaining two latent frames form $\vz_0$, each covering four future
frames.
The target $\vz_0$ therefore has the same size for every $N$.
The future frames serve only as training targets and are unavailable
at inference.
We cache all VAE latents before training.

\noindent
\textbf{Input tokenization.}
The patch embedding $P_{\mathrm v}$ maps each $30\times52$ latent frame to
$15\times26=390$ tokens of dimension $d_{\mathrm v}=3072$.
The future-video tokens $\vf$ thus contain 780 tokens.
We embed the velocity $\dot\vp_t$ and each noisy waypoint of $\va_\sigma$
with separate two-layer SiLU MLPs.
After layer normalization, these embeddings form the $K+1=9$ action tokens
$\va$ of dimension $d_{\mathrm a}=768$.
All tokens share one temporal axis, on which the positions of the
future tokens do not depend on $N$.
The velocity token is placed at the position of the first future latent frame,
whereas the eight waypoints are spaced uniformly between the positions of
the two future latent frames.
As in the backbone, video tokens use a factorized 3D rotary embedding over
time, row, and column.
Action tokens apply a one-dimensional rotary embedding of their temporal
position to all frequency pairs.
We embed the ego state $\vstate_t$ into three tokens for the ego
cross-attention branch.
One two-layer SiLU MLP encodes the velocity with the acceleration, and
another encodes the four recent ego poses.
A learned embedding encodes the navigation command.
For the instruction $c_t$, we precompute $512\times4096$ features with the
frozen umT5 text encoder.
The text MLP of the video expert maps them to 512 instruction tokens of
dimension $d_{\mathrm v}$.

\noindent
\textbf{Heterogeneous MoT.}
We use the 30 blocks of the Wan2.2-TI2V-5B DiT~\cite{wan} as the video
expert.
Following the video--action modeling paradigm~\cite{driveva,simwam}, the
action expert is a narrower transformer of the same depth.
The hidden dimensions of their feed-forward layers are 14336 and 3584,
respectively.
In each block, both experts project their tokens to queries, keys, and
values in a shared space of 24 heads of dimension 128.
Each expert keeps its own projections, and the action projections lift
tokens of dimension $d_{\mathrm a}$ into this head space.
Queries and keys are RMS-normalized before the rotary embedding.
One masked self-attention then mixes the concatenated tokens of both
experts.
Each expert maps its attention output back with its own output projection,
followed by its own feed-forward layer.
As in the backbone, adaptive layer normalization derives shifts, scales,
and gates from a sinusoidal embedding of the flow time.
History tokens receive flow time~0, whereas the future-video tokens $\vf$
and action tokens $\va$ receive $\sigma$.
The video tokens cross-attend to the instruction tokens in every block.
The action expert reuses this text cross-attention through a learned
up-projection to $d_{\mathrm v}$ and a down-projection back to
$d_{\mathrm a}$.
A separate cross-attention, without a mask or rotary embedding, conditions
the action expert on the three ego tokens.
In the joint self-attention mask, a history token
attends only to history tokens.
The future-video tokens $\vf$ and action tokens $\va$ attend to all
tokens.
Under this mask, history tokens with flow time~0 depend only on
$\vz^{\mathrm H}$ and $c_t$.
Within one decision, we therefore compute their keys and values once,
reusing them at every denoising step.

\noindent
\textbf{Joint velocity prediction.}
The video head reads the future-video tokens $\vf$ after the last block.
As in the backbone, it applies adaptive layer normalization with a linear
map before unpatchifying to the latent grid of $\vz_0$.
The action head applies layer normalization with a two-layer SiLU MLP to
the $K$ waypoint tokens of $\va$.
Both streams follow the path of \cref{eq:flow_path} at one shared flow time
$\sigma$, with independent noise $\beps_{\mathrm v}$ and $\beps_{\mathrm a}$.
The expectations of $\gL_{\mathrm{FM,v}}$ and $\gL_{\mathrm{FM,a}}$ are
also taken over the frame count $N$.
Each MSE averages over the $2\cdot48\cdot30\cdot52$ entries of $\vz_0$ or
the $3K=24$ entries of $\va_0$.
History latents and the velocity token are therefore excluded.
To sample $\sigma$, we draw a base time $r$ uniformly from a grid of 1000
values in $(0,1]$.
We then map it to $\sigma=s_\mu(r)=\mu r/(1+(\mu-1)r)$ with $\mu=5$, as in
the video backbone~\cite{wan}.
This shift places more samples near the noise end.
We keep the timestep weight $w(\sigma)$ of the backbone training scheduler.
It subtracts the value at $\sigma=1$ from $\exp(-2(\sigma-\frac12)^2)$,
normalizing the result to unit mean over the training grid.
The weight thus peaks at $\sigma=\frac12$ and vanishes at $\sigma=1$.

\noindent
\textbf{World action coupling.}
On the path of \cref{eq:flow_path}, the regression target
$\beps_{\mathrm a}-\va_0$ of the planning loss equals
$(\va_\sigma-\va_0)/\sigma$.
At a fixed flow time $\sigma>0$, the optimum in
\cref{eq:conditional_action_velocity} thus becomes
$(\va_\sigma-\E[\va_0\mid\vz_\sigma,\va_\sigma,\sigma,\gC_t])/\sigma$,
which is determined by the posterior
$p(\va_0\mid\vz_\sigma,\va_\sigma,\gC_t)$ of the clean trajectory.
Because $\vz_\sigma$ and $\va_\sigma$ are corrupted independently given
$(\vz_0,\va_0)$, Bayes' rule factorizes this posterior as
\begin{equation}
  \begin{aligned}
    &p(\va_0\mid\vz_\sigma,\va_\sigma,\gC_t)\\
    &\quad\propto p(\va_\sigma\mid\va_0)\,
      p(\vz_\sigma\mid\va_0,\gC_t)\,p(\va_0\mid\gC_t).
  \end{aligned}
  \label{app:eq:trajectory_posterior}
\end{equation}
The first factor is the Gaussian corruption kernel of the
trajectory, whereas the last factor is its prior.
The middle factor weights each candidate trajectory $\va_0$ by the
likelihood of the noisy future video $\vz_\sigma$ under that trajectory.
At $\sigma=1$, both corrupted inputs are pure noise, and the posterior
reduces to the prior $p(\va_0\mid\gC_t)$.
For $\sigma<1$, the middle factor can vary with $\va_0$.
The optimal trajectory velocity therefore depends on the future video
$\vz_\sigma$ being generated at the same flow time.

\subsection{Semantic and Geometric Visual Experts}
\label{app:sec:future_readouts}

The two visual experts share the expert interface of
\cref{eq:readout_interface}, whereas their targets, prediction heads, and
losses are teacher-specific.

\noindent
\textbf{Visual expert architecture.}
In each expert block, a feed-forward layer follows the attention of
\cref{eq:register_update}.
As in the backbone, adaptive layer normalization modulates both layers with
the flow time $\sigma$.
\Cref{tab:hyperparams} lists the zero-based source blocks $\gS$, the
register count, and the token dimension $d_{\mathrm r}$ of both experts.

\noindent
\textbf{Semantic targets.}
The semantic expert predicts DINOv3 ViT-B/16 patch
features~\cite{dinov3} of the recorded future frames.
For each future frame $\vx_{t+\tau}$ at $\tau\in\{0.5,1.0,\dots,4.0\}$\,s,
the native $30\times52$ feature grid of the $480\times832$ image is
average-pooled to $15\times26$,
\begin{equation}
  \mY_{\mathrm{sem},\tau}
  =
  \sg
  \left[\pool\!\left(T_{\mathrm{DINO}}(\vx_{t+\tau})\right)\right],
  \label{app:eq:semantic_target}
\end{equation}
where $\sg$ denotes stop-gradient.
We stack the eight frames into
$\mY_{\mathrm{sem}}\in\R^{3120\times768}$ in the register order.
The patch-level target retains spatial indexing rather than reducing each
frame to one global embedding.
CLS features are not used by this loss.
Predicted and target features are $\ell_2$-normalized along the feature
dimension.
We then minimize the masked patch-wise cosine distance
\begin{equation}
  \gL_{\mathrm{sem}}
  =
  \frac{1}{|\gB_+|}
  \sum_{b\in\gB_+}
  \frac{\sum_i m_{bi}
    \left[1-\cosim(\widehat{\vy}_{bi},\vy_{bi})\right]}
       {\sum_i m_{bi}},
  \label{app:eq:semantic_loss}
\end{equation}
where $\vy_{bi}$ denotes the $i$-th target row of sample $b$, while
$\widehat{\vy}_{bi}$ denotes the corresponding prediction.
The validity mask $m_{bi}$ marks the future frames with available teacher
features, whereas $\gB_+$ contains the samples with at least one valid
target.
The mask equals one on NAVSIM, where all eight future frames have
teacher features.
In \cref{fig:overview}, the PCA colors and the displayed target frames
are visualization choices.
The supervision uses the full feature dimension over the whole 4\,s
horizon.

\begin{figure}[tp]
  \centering
  \includegraphics[width=0.55\linewidth]{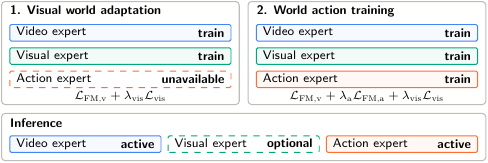}
  \caption{\textbf{Training schedule and inference.}
  The first stage (visual world adaptation) trains the video and visual
  experts without an action expert or future ego-pose supervision.
  Additional driving videos can therefore be used in this
  stage (\cref{fig:video_pretraining}).
  The second stage (world action training) adds the action expert and
  trains all three experts jointly.
  The visual expert is optional at inference.}
  \label{fig:training}
\end{figure}

\noindent
\textbf{Geometric targets.}
The geometric expert uses the same interface and source-block indices with
$d_{\mathrm{r}}=768$.
Its register states after the last four blocks,
$\mR^{(2)},\dots,\mR^{(5)}$, are linearly projected and decoded per future
frame by a DPT head initialized from Depth Anything 3~\cite{depthanything3},
producing metric depth maps $\widehat{\mY}_{\mathrm{dep},\tau}$.
The DPT output is resized to the target resolution and scaled by
a learned global factor.
DVGT-2~\cite{dvgt2} supplies the future depth targets
\begin{equation}
  \mY_{\mathrm{dep},\tau}
  =
  \sg
  \left[T_{\mathrm{DVGT}}(\gO_{\mathrm{target}})_\tau\right].
  \label{app:eq:depth_target}
\end{equation}
Here $\gO_{\mathrm{target}}$ denotes the recorded frames of the
training clip.
Like the semantic targets, the depth targets are computed per future frame.
Following the causal inference of DVGT-2, the target
$\mY_{\mathrm{dep},\tau}$ depends only on $\vx_{t+\tau}$ and the three
preceding recorded frames.
Neither teacher processes the generated video
or serves as an input to the backbone.
DVGT-2 also provides a confidence $q_i\in[0,1]$ for every target pixel $i$.
With the target depth $d_i$ and the prediction $\hat d_i$ at pixel
$i$, the loss of one sample over all pixels of its eight future frames is
\begin{equation}
  \ell_{\mathrm{dep}}
  =\frac{\sum_i\omega_i\,
     \rho_\beta\big(\log\max(\hat d_i,10^{-4})-\log d_i\big)}
    {\sum_i\omega_i},
  \label{app:eq:depth_loss}
\end{equation}
where $\rho_\beta$ is the SmoothL1 penalty with $\beta=0.1$.
The weights are
$\omega_i=(\omega_0+(1-\omega_0)q_i)\,\mathbb{I}[2\leq d_i\leq80]$,
with $\omega_0=0.25$ and depths in meters.
The loss of the geometric expert is
\begin{equation}
  \gL_{\mathrm{dep}}(\theta,\phi_{\mathrm{dep}})
  =
  \E\left[\ell_{\mathrm{dep}}\right],
  \label{app:eq:readout_loss}
\end{equation}
where samples without valid pixels contribute zero.

\subsection{Training Objective and Schedule}
\label{app:sec:readout_training}

The full objective trains the three experts jointly.
In practice, we optimize it in the two stages of \cref{fig:training}.
The first stage adapts the video and visual experts without ego-pose
supervision, whereas the second stage adds the action expert for joint
training.
We train the video expert $\theta_{\mathrm v}$, including its patch
embedding, text MLP, and output head.
The trainable action expert $\theta_{\mathrm a}$ includes its token
embeddings, ego embeddings, and output head.
The remaining trainable parameters $\phi=\phi_k$ belong to the selected
semantic or geometric visual expert.
Here a \emph{visual expert} denotes the trainable semantic or geometric
module, not the frozen teacher that produces its
supervision targets.
The VAE, text encoder, and teachers remain frozen in both stages.
The visual expert loss is
\begin{equation}
  \gL_{\mathrm{vis}}
  =
  \gL_k,\qquad k\in\{\mathrm{sem},\mathrm{dep}\},
  \label{app:eq:visual_supervision}
\end{equation}
where $k$ selects the semantic or geometric expert. The unweighted
expert loss is scaled once by $\lambda_{\mathrm{vis}}>0$ in the training
objectives below.
Unlike the flow losses, neither expert loss is multiplied by
$w(\sigma)$.
A different expert changes the supervision space, whereas the
training stages stay the same.
Since every selected source block has index $\ell\leq21$, $\gL_{\mathrm{vis}}$ reaches
the backbone only through its embeddings and blocks $0$--$21$.
Because the two expert losses differ in scale from each other and from
$\gL_{\mathrm{FM,v}}$, we set $\lambda_{\mathrm{vis}}$ by gradient magnitude
rather than loss value.
We choose it so that the gradient norms of
$\lambda_{\mathrm{vis}}\gL_{\mathrm{vis}}$ and $\gL_{\mathrm{FM,v}}$ with
respect to these blocks are approximately equal.
This gives $\lambda_{\mathrm{vis}}=1.25$ for the semantic expert and
$\lambda_{\mathrm{vis}}=0.75$ for the geometric expert.
Each value is kept in both stages.
We use $\lambda_{\mathrm a}=1$ for the planning loss.
A superscript $(s)$ denotes parameters at the end of the $s$-th stage.

\noindent
\textbf{First stage.}
Starting from the pretrained video expert, we adapt it together with the
selected visual expert by solving
\begin{equation}
  \min_{\theta_{\mathrm{v}},\phi}\;
  \gL_{\mathrm{FM,v}}+\lambda_{\mathrm{vis}}\gL_{\mathrm{vis}}.
  \label{app:eq:stage1_world_adaptation}
\end{equation}
The video loss retains future-generation supervision, while the
visual expert loss makes semantic or geometric information readable from
the intermediate future states.
The action expert is absent, together with its ego-state input
branch.
No future ego poses are therefore used as supervision targets.
The video expert remains conditioned on the instruction $c_t$.
Teacher targets are computed from the training videos without map
annotations or additional manual scene labels.
This stage can therefore use additional driving videos without
trajectory supervision.
These videos still require their recorded ego motion, from which we
derive the navigation command and the ego speed of $c_t$.
The action expert is then introduced on top of future representations
that are already adapted to driving scenes.

\noindent
\textbf{Second stage.}
We initialize the video and visual experts from
$(\theta_{\mathrm{v}}^{(1)},\phi^{(1)})$.
The action expert is added together with the action source of the visual
expert, whose projections are initialized to zero.
We then optimize all three experts jointly by solving
\begin{equation}
  \min_{\theta_{\mathrm{v}},\theta_{\mathrm{a}},\phi}\;
  \underbrace{
    \gL_{\mathrm{FM,v}}
    +\lambda_{\mathrm{a}}\gL_{\mathrm{FM,a}}
    +\lambda_{\mathrm{vis}}\gL_{\mathrm{vis}}
  }_{\gL_{\mathrm{total}}}.
  \label{app:eq:total_loss}
\end{equation}
The action expert thereby learns to plan from the adapted future
representations.
In the joint attention of \cref{app:sec:joint_model}, the action queries
read video keys and values at every block, while the future-video
queries also attend to the action states.
For one training example, let
$\vu_{\mathrm v}=\beps_{\mathrm v}-\vz_0$,
$\ell_{\mathrm{FM,v}}=w(\sigma)\MSE(\widehat{\vu}_{\mathrm v},\vu_{\mathrm v})$,
$D_{\mathrm v}=\dim\vu_{\mathrm v}$, and
$J_{\mathrm{v,a}}=\partial\widehat{\vu}_{\mathrm v}/\partial\theta_{\mathrm a}$,
with velocities flattened.
Then
\begin{equation}
  \nabla_{\theta_{\mathrm a}}\ell_{\mathrm{FM,v}}
  =\frac{2w(\sigma)}{D_{\mathrm v}}\,
    J_{\mathrm{v,a}}^{\top}
    (\widehat{\vu}_{\mathrm v}-\vu_{\mathrm v}).
  \label{app:eq:video_action_gradient}
\end{equation}
The video loss therefore also trains the action states that
support future-video prediction.
The planning loss in turn adapts the video expert, while the video loss
and the visual expert loss keep supervising its future representations.
The same formulation applies to both the semantic and the geometric
expert.

\subsection{Inference with an Optional Visual Expert}
\label{app:sec:inference}

At inference, the teachers are not required.
We integrate both modalities synchronously with three explicit Euler
steps on the grid $\sigma_n=s_5(1-n/3)$, $n=0,\dots,3$, which gives
$(\sigma_0,\dots,\sigma_3)=(1,\frac{10}{11},\frac57,0)$.
Each step computes
\begin{equation}
  \begin{aligned}
    (\widehat{\vu}_{\mathrm{v},n},\widehat{\vu}_{\mathrm{a},n})
      &=u_\theta(\vz_{\sigma_{n}},\va_{\sigma_{n}},\sigma_{n};\gC_t),\\
    \vz_{\sigma_{n+1}}
      &=\vz_{\sigma_{n}}+(\sigma_{n+1}-\sigma_{n})\,\widehat{\vu}_{\mathrm{v},n},\\
    \va_{\sigma_{n+1}}
      &=\va_{\sigma_{n}}+(\sigma_{n+1}-\sigma_{n})\,\widehat{\vu}_{\mathrm{a},n}.
  \end{aligned}
  \label{app:eq:joint_sampler}
\end{equation}
No classifier-free guidance is used.
The history keys and values are computed once per decision.
We obtain the plan from $\va_{\sigma_{3}}$ by inverting the pose
normalization of \cref{app:sec:joint_model}.

The trained visual expert, comprising its registers, expert blocks,
and prediction head, is optional at inference.
It can predict semantic features or depth, or it can be omitted to save
computation.
Because the backbone never reads the registers $\mR$ or their predictions
$\widehat{\mY}_k$, omitting the expert leaves $u_\theta$ unchanged.
Every state of \cref{app:eq:joint_sampler} is therefore identical with or
without the expert, including the returned trajectory.
This equivalence holds for fixed trained weights, which visual expert
supervision has already shaped during training.
Omitting the expert thus removes only its own cost, while the
future-video tokens $\vf$ remain part of the joint attention.
Planning does not require decoding the predicted latents to pixels.

\section{Additional Experimental Details}

\subsection{\texorpdfstring{Additional Dataset Details}{Datasets}}
\label{app:sec:datasets}

\noindent
\textbf{NAVSIM.}
NAVSIM~\cite{navsim} builds a planning benchmark from real-world driving logs.
Each plan covers 4\,s and is scored in non-reactive simulation, where the
other agents follow their logged motion.
NAVSIM-v1 scores a plan with
\begin{equation}
  \mathrm{PDMS}
  =\mathrm{NC}\cdot\mathrm{DAC}\cdot
   \frac{5\,\mathrm{TTC}+5\,\mathrm{EP}+2\,\mathrm{C}}{12},
  \label{app:eq:pdms}
\end{equation}
where NC denotes no at-fault collisions, DAC drivable-area compliance,
TTC time-to-collision, EP ego progress, and C comfort.
NAVSIM-v2~\cite{navsimv2} refines C into history comfort (HC).
It further adds driving-direction compliance (DDC), traffic-light compliance
(TLC), lane keeping (LK), and extended comfort (EC), which gives
\begin{equation}
  \begin{aligned}
    \mathrm{EPDMS}
    &{}=\mathrm{NC}\cdot\mathrm{DAC}\cdot\mathrm{DDC}\cdot\mathrm{TLC}\\
    &\quad{}\cdot\frac{5\,\mathrm{TTC}+5\,\mathrm{EP}
      +2\,(\mathrm{LK}+\mathrm{HC}+\mathrm{EC})}{16}.
  \end{aligned}
  \label{app:eq:epdms}
\end{equation}
Each term of \cref{app:eq:epdms} is set to 1 when the logged human
trajectory scores zero on it.
The planner is therefore not penalized for infractions that the human driver
also commits.
On \texttt{navhard}, a second stage renders follow-up scenes from shifted or
rotated ego states with Gaussian splatting.
The first-stage EPDMS of each scene is multiplied by a weighted average of the
second-stage EPDMS over its follow-up scenes.
Follow-up scenes that start closer to the end of the first-stage plan receive
larger weights.

\begin{figure*}[tp]
  \centering
  \includegraphics[width=\textwidth]{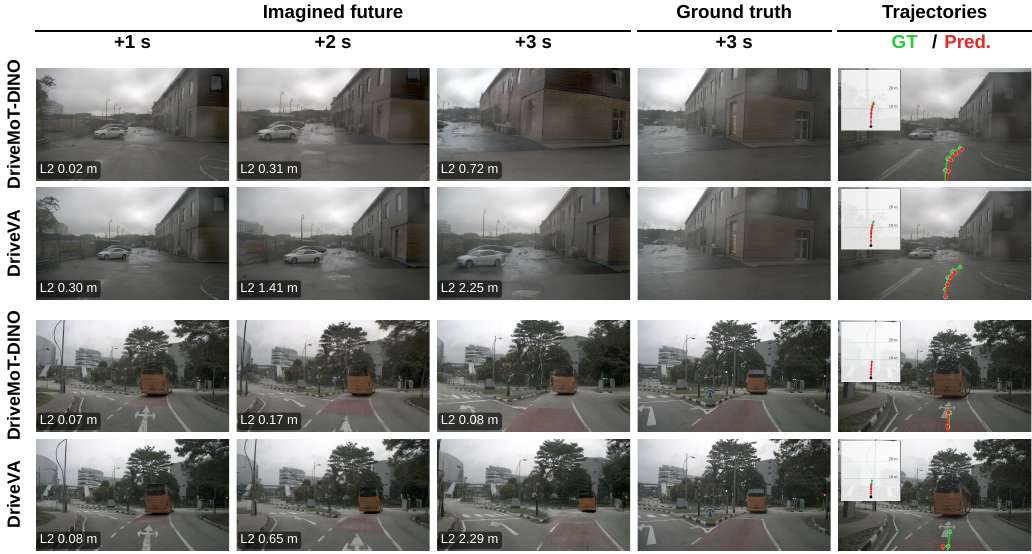}
  \caption{\textbf{Video--trajectory consistency on nuScenes.}
  Two zero-shot scenes: a rain scene in which the logged vehicle turns
  right (top) and a slow start behind a bus through an intersection (bottom).
  Rows: DriveMoT-DINO and the released DriveVA.
  The first three columns show the imagined future at +1, +2, and +3\,s,
  whereas the fourth column shows the recorded frame at +3\,s. The last column overlays the logged trajectory (green) and the predicted
  trajectory (red) on the current frame, with a top-down view in the inset.
  L2 denotes the trajectory error at each horizon.
  In the top scene DriveMoT-DINO imagines the turn and plans it. DriveVA instead
  imagines and plans a straight path.
  In the bottom scene DriveMoT-DINO imagines the bus moving ahead and matches the logged
  progress. DriveVA, in contrast, imagines a slower scene and falls 2\,m behind.}
  \label{fig:nusc_rain_turn}
\end{figure*}

\noindent
\textbf{nuScenes.}
nuScenes~\cite{nuscenes} contains 1,000 driving scenes of 20\,s each,
recorded in Boston and Singapore.
We use its validation split for zero-shot open-loop planning.
The L2 error measures the distance between planned and logged ego positions,
whereas the collision rate is the fraction of plans whose ego box overlaps an
annotated object.
\Cref{fig:nusc_rain_turn} shows two zero-shot examples.

\noindent
\textbf{HUGSIM.}
HUGSIM~\cite{hugsim} reconstructs real driving sequences with 3D Gaussian
splatting for closed-loop evaluation.
The planner observes camera views rendered at its current pose, while the
simulator updates the states of the ego vehicle and the surrounding actors.
Its 345 pre-challenge scenarios are built from four widely used open-loop
driving datasets, such as nuScenes~\cite{nuscenes} and KITTI-360~\cite{kitti360}. Route completion (RC) is the fraction of the route driven before the episode
ends.
The HD-Score multiplies RC by the mean per-frame driving score, which combines
no-collision, drivable-area compliance, time-to-collision, and comfort.

\noindent
\textbf{PAI.}
PhysicalAI-Autonomous-Vehicles (PAI)~\cite{pai} contains about 1,700 hours
of 20\,s clips recorded in 25 countries, with videos from seven cameras.
We use only the front wide-angle camera.
As an example, the 1,000\,h set of \cref{fig:video_pretraining} takes all
837 hours of the training split and 163 hours of the validation split,
178,930 clips in total.
The test split is untouched.
Each frame is reprojected into the NAVSIM front-camera model at
$480\times832$ and sampled at 2\,Hz.
A training sample is a 13-frame window with 2\,s of history and 4\,s of
future.
The smaller sets are built in the same way from subsets of the training
clips.
The trajectories for the planning loss, the speed, and the navigation
command are derived from the recorded ego motion.
The first stage uses only the speed and the command, which form the
instruction $c_t$.
The trajectories serve as targets of the planning loss only in the
variant of \cref{fig:video_pretraining} that also uses the PAI ego
poses.
The DINOv3 targets are computed from the frames.
No human annotation is therefore used.

\subsection{\texorpdfstring{Additional Implementation Details}{Implementation Details}}
\label{app:sec:implementation}

\Cref{tab:hyperparams} lists the architecture, training, and inference
settings used in \cref{sec:experiments}.

\noindent
\textbf{Baselines.}
Baseline results are copied from published papers whenever they are
reported under our protocols.
Otherwise, we evaluate the publicly released weights with the official
implementation of each method under the same protocols as \ours{}. All benchmark scores are computed with the official evaluation code or the
published protocols of \cref{sec:datasets}.
Our NAVSIM-v2 scores use the official code after the correction of its
human-error filter.
Baseline results known to predate this correction are omitted
or replaced with corrected evaluations.
Specifically, the LTF and RAP-DINO results on \texttt{navhard} are
taken from EponaV2~\cite{eponav2}, as is the human reference on
\texttt{navtest}.
The nuScenes results of DriveWAM and SimWAM are taken from
SimWAM~\cite{simwam}.

\noindent
\textbf{DriveVA.}
DriveVA~\cite{driveva}\footnote{\url{https://github.com/xiaomi-mlab/DriveVA}}
builds on the pretrained video generation model Wan2.2-TI2V-5B~\cite{wan}
and decodes future video latents jointly with action tokens.
It further uses video continuation for longer and more consistent rollouts.
Our zero-shot evaluation on nuScenes follows its protocol.

\noindent
\textbf{DriveWAM.}
DriveWAM~\cite{drivewam}\footnote{\url{https://github.com/chenshi3/DriveWAM}}
adapts a pretrained video diffusion transformer into an autoregressive
video--action policy.
Video and action tokens form one temporal sequence, which is trained with a
joint flow-matching objective.
Its scene-evolving guidance uses a frozen vision-language model to provide a
semantic intent for each chunk of the sequence.

\noindent
\textbf{SimWAM.}
SimWAM~\cite{simwam}\footnote{\url{https://github.com/H-EmbodVis/SimWAM}}
co-trains a video expert initialized from Wan2.2-TI2V-5B~\cite{wan} with a
lightweight action expert, using the video branch only as training
supervision.
Both experts are trained with joint flow matching.
The design supports several pretrained video backbones while the action
expert scales independently.

\begin{wraptable}{r}{0.48\linewidth}
\centering
\setlength{\tabcolsep}{2.5pt}
\fitlinewidth{%
\begin{tabular}{lll|ccccccccc|c|c}
\toprule
\textbf{Method} & \textbf{PAI} & \textbf{Stage} & \textbf{NC} & \textbf{DAC} & \textbf{DDC} & \textbf{TLC} & \textbf{EP} & \textbf{TTC} & \textbf{LK} & \textbf{HC} & \textbf{EC} & \textbf{Score} & \textbf{EPDMS} \\
\midrule
\multirow{2}{*}{DriveMoT-Base} & \multirow{2}{*}{0\,h} & S1 & 98.0 & 95.8 & 99.8 & 99.8 & 82.9 & 97.3 & 97.1 & 97.8 & 82.2 & 85.4 & \multirow{2}{*}{39.9} \\
 & & S2 & 85.8 & 78.1 & 88.9 & 98.4 & 83.9 & 82.1 & 52.7 & 96.7 & 56.1 & 47.1 & \\
\midrule
\multirow{2}{*}{DriveMoT-DINO} & \multirow{2}{*}{0\,h} & S1 & 97.7 & 96.1 & 99.8 & 99.8 & 83.7 & 97.0 & 97.4 & 97.8 & 80.7 & 85.6 & \multirow{2}{*}{41.0} \\
 & & S2 & 85.5 & 78.5 & 88.4 & 98.3 & 84.6 & 81.2 & 51.4 & 96.7 & 58.9 & 47.9 & \\
\midrule
\multirow{2}{*}{DriveMoT-Base} & \multirow{2}{*}{1,000\,h} & S1 & 97.7 & 95.3 & 99.4 & 99.6 & 83.2 & 97.4 & 97.2 & 97.8 & 76.4 & 83.9 & \multirow{2}{*}{42.4} \\
 & & S2 & 86.8 & 81.1 & 89.1 & 98.2 & 85.0 & 82.0 & 52.7 & 95.9 & 61.2 & 50.2 & \\
\midrule
\multirow{2}{*}{DriveMoT-DINO} & \multirow{2}{*}{1,000\,h} & S1 & 98.6 & 96.0 & 99.9 & 99.7 & 82.7 & 97.8 & 97.9 & 97.6 & 79.9 & 85.9 & \multirow{2}{*}{43.9} \\
 & & S2 & 88.1 & 80.2 & 89.9 & 98.4 & 83.7 & 83.7 & 52.1 & 95.6 & 64.1 & 50.9 & \\
\bottomrule
\end{tabular}%
}
\caption{Sub-metrics on \texttt{navhard} for the scaling study of
\cref{fig:video_pretraining}, with and without 1,000\,h of additional PAI
videos. The PAI videos are used without ego-pose supervision.}
\label{app:tab:navhard_pai}
\end{wraptable}

\noindent
\textbf{DrivoR and HUGSIM.}
DrivoR~\cite{drivor} is an end-to-end planner whose pretrained ViT encoder
condenses multi-camera features into camera-aware register tokens.
One lightweight transformer decoder generates candidate trajectories,
whereas a second decoder scores them with interpretable sub-scores trained
to mimic an oracle.
We run its official
implementation\footnote{\url{https://github.com/valeoai/DrivoR}} for the
episodes in \cref{fig:hugsim_closedloop} and
\cref{fig:hugsim_episodes}.
Our HUGSIM evaluations use the official
simulator\footnote{\url{https://github.com/hyzhou404/HUGSIM}} with the
code corrections of DrivoR.
The HUGSIM results of VAD, LTF, UniAD, and DrivoR are therefore copied from
DrivoR, which evaluates them with the same corrected code.

\noindent
\textbf{Visual corruptions.}\label{app:sec:corruptions}
The corruptions in \cref{fig:corruption_robustness} and
\cref{fig:degraded_future} are defined in the style of
ImageNet-C~\cite{imagenetc}.
They are applied only to the observed frames after resizing to
$480\times832$.
The ego state and the scoring therefore remain unchanged.
Let $\vx\in[0,1]^{H\times W\times3}$ be an observed frame.
Sensor noise adds
$\epsilon\sim\mathcal{N}(0,(\sigma_{\mathrm{gray}}/255)^2)$ independently
to every pixel and color channel, where $\sigma_{\mathrm{gray}}$ denotes
the standard deviation in 8-bit gray levels.
Low light applies $g\,\vx^{\gamma}$ with $\gamma>1$ and $g<1$.
Over-exposure uses the same mapping with $\gamma<1$ and $g>1$.
Fog follows the atmospheric scattering model $t\,\vx+(1-t)\,A$ with
airlight $A\in[0.805,0.865]$.
Without depth, the transmission $t(r)=1-\beta\min\{1,\,1.6\,(1-r)\}$
depends on the image row $r\in[0,1]$, counted from top to bottom.
The upper part of the image is therefore hazed most, whereas the road
ahead stays clearest.
Each corrupted frame is clamped to $[0,1]$ and converted back to an
8-bit image.
Noise is redrawn for every frame, whereas the other three corruptions are
drawn once per scene and shared by all observed frames.
Every model therefore receives identical corrupted frames, since the
draws depend only on the scene.
Levels 1--5 use $\sigma_{\mathrm{gray}}\in\{1,2,4,6,9\}$ for noise and
$\beta\in\{0.10,0.20,0.35,0.50,0.65\}$ for fog.
For low light, $(\gamma,g)$ ranges from $(1.20,0.95)$ to $(2.30,0.64)$,
whereas over-exposure ranges from $(0.88,1.08)$ to $(0.50,1.52)$.

\needspace{12\baselineskip}
\section{\texorpdfstring{Additional Experimental Results}{Additional Experimental Results}}

\subsection{\texorpdfstring{Full NAVSIM Results}{Full NAVSIM Results}}

\Cref{tab:navtest} lists the NAVSIM-v1 and NAVSIM-v2 sub-metrics on
\texttt{navtest} for all methods.
PDMS follows \cref{app:eq:pdms}, whereas EPDMS follows
\cref{app:eq:epdms}.
For the scaling study of \cref{fig:video_pretraining},
\cref{app:tab:navhard_pai} lists the \texttt{navhard} sub-metrics with and
without 1,000\,h of additional PAI videos.

\subsection{\texorpdfstring{Inference Cost of History Reuse}{Inference Cost of History Reuse}}
\wrapafterheading
\begin{wraptable}{r}{0.48\linewidth}
\centering
\setlength{\tabcolsep}{2.5pt}
\fitlinewidth{%
\begin{tabular}{@{}c@{}}
\setlength{\tabcolsep}{14.815pt}%
\begin{tabular}{l|ccccc|c}
\toprule
\textbf{History $\vh$} & \textbf{NC} & \textbf{DAC} & \textbf{EP} & \textbf{TTC} & \textbf{C} & \textbf{PDMS} \\
\midrule
Masked & 99.0 & 98.3 & 83.8 & 98.7 & 100.0 & 91.5 \\
Bidirectional & 99.2 & 98.1 & 84.1 & 98.9 & 100.0 & 91.6 \\
\bottomrule
\end{tabular}\\
\noalign{\vskip 7pt}
\begin{tabular}{ll|ccccccccc|c|c}
\toprule
\textbf{History $\vh$} & \textbf{Stage} & \textbf{NC} & \textbf{DAC} & \textbf{DDC} & \textbf{TLC} & \textbf{EP} & \textbf{TTC} & \textbf{LK} & \textbf{HC} & \textbf{EC} & \textbf{Score} & \textbf{EPDMS} \\
\midrule
\multirow{2}{*}{Masked} & S1 & 98.0 & 95.8 & 99.8 & 99.8 & 82.9 & 97.3 & 97.1 & 97.8 & 82.2 & 85.4 & \multirow{2}{*}{39.9} \\
 & S2 & 85.8 & 78.1 & 88.9 & 98.4 & 83.9 & 82.1 & 52.7 & 96.7 & 56.1 & 47.1 & \\
\midrule
\multirow{2}{*}{Bidirectional} & S1 & 98.0 & 94.4 & 99.9 & 99.8 & 83.1 & 97.4 & 96.8 & 97.8 & 80.6 & 84.0 & \multirow{2}{*}{40.1} \\
 & S2 & 85.0 & 78.7 & 89.3 & 98.4 & 84.0 & 81.8 & 51.9 & 96.6 & 58.8 & 48.0 & \\
\bottomrule
\end{tabular}
\end{tabular}%
}
\caption{Sub-metrics of DriveMoT-Base with the history mask or with
bidirectional attention. Top: \texttt{navtest}. Bottom: \texttt{navhard}.
The mask changes PDMS and EPDMS by at most 0.2, while its history reuse
lowers the latency per decision by 1.4$\times$ (\cref{app:tab:kv_cache}).}
\label{app:tab:history_attention}

\vspace{8pt}
\centering
\setlength{\tabcolsep}{5pt}
\fitlinewidth{%
\begin{tabular}{l|cc|cc}
\toprule
\textbf{History $\vh$} & \textbf{TFLOPs / step} & \textbf{ms / step} & \textbf{TFLOPs / decision} & \textbf{ms / decision} \\
\midrule
Recomputed & 27.4 & 100.8 & 82.3 & 302 \\
Reused     &  9.3 &  56.5 & 46.0 & 216 \\
\midrule
Reduction factor & $3.0\times$ & $1.8\times$ & $1.8\times$ & $1.4\times$ \\
\bottomrule
\end{tabular}%
}
\caption{Sampling cost with recomputed or reused history keys and
values. Per-step columns report the steps after the first, whereas
per-decision columns sum all three steps.}
\label{app:tab:kv_cache}

\vspace{-1em}
\end{wraptable}

\noindent
\textbf{Setup.}
As described in \cref{app:sec:joint_model}, the history tokens $\vh$
do not attend to $\vf$ or $\va$, while their flow time stays at~0.
Their keys and values therefore stay fixed within one decision.
We compute them in the first Euler step.
The remaining steps reuse them while updating only the future-video tokens
$\vf$ and the action tokens $\va$.
We measure the sampling cost of the video and action experts on
\texttt{navtest} with three Euler steps.
The measurement uses one H100 GPU at batch size~1.

\noindent
\textbf{Results.}
\Cref{app:tab:kv_cache} compares recomputing the history at every step with
reusing its keys and values.
Reuse removes 66\% of the FLOPs and 44\% of the latency in each later step.
Over the three steps of one decision, it removes 44\% of the FLOPs and 28\%
of the latency, a 1.4$\times$ reduction in sampling latency.
The latency gain is smaller than the FLOP gain because the shorter steps
are limited by kernel launch overhead at batch size~1.
The reused keys and values give trajectories identical to recomputation.
History reuse therefore lowers the inference cost without changing the
planning scores.

\noindent
\textbf{History attention.}
\Cref{app:tab:history_attention} lists the sub-metrics of the
history-attention ablation in the main text.
These preliminary experiments inform the future design of streaming
autoregressive inference with cached history keys and values for
closed-loop planning.

\subsection{\texorpdfstring{Prediction Quality of the Visual Experts}{Prediction Quality of the Visual Experts}}
\suppressfloats[t]
\begin{table}[t]
\centering
\setlength{\tabcolsep}{4pt}
\scalebox{0.85}{%
\begin{tabular}{l|cccc}
\toprule
\textbf{Prediction} & +1\,s & +2\,s & +4\,s & Avg \\
\midrule
\multicolumn{5}{l}{\textit{Semantic features vs.\ DINOv3 (Cos $\uparrow$ / CKNNA $\uparrow$)}} \\
Observed frame & 0.900 / 0.800 & 0.858 / 0.726 & 0.816 / 0.660 & 0.861 / 0.732 \\
DriveMoT-DINO & 0.951 / 0.872 & 0.942 / 0.847 & 0.922 / 0.788 & 0.938 / 0.837 \\
\midrule
\multicolumn{5}{l}{\textit{Metric depth (AbsRel $\downarrow$ / $\delta_1$ $\uparrow$)}} \\
DVGT-2 (future frame) vs.\ LiDAR & 0.106 / 0.901 & 0.107 / 0.900 & 0.107 / 0.900 & 0.107 / 0.900 \\
Observed frame vs.\ LiDAR & 0.242 / 0.732 & 0.311 / 0.654 & 0.386 / 0.585 & 0.309 / 0.662 \\
DriveMoT-Depth vs.\ LiDAR & 0.124 / 0.881 & 0.154 / 0.846 & 0.209 / 0.782 & 0.161 / 0.838 \\
DriveMoT-Depth vs.\ DVGT-2 & 0.089 / 0.924 & 0.117 / 0.894 & 0.167 / 0.840 & 0.123 / 0.887 \\
\bottomrule
\end{tabular}%
}
\caption{\textbf{Prediction quality of the visual experts on \texttt{navtest}.} The experts read DINOv3 features and metric depth of future frames from the future states. All outputs are compared on the recorded future frames. DVGT-2 (future frame) runs on these frames and serves as a perception reference, not as a forecast. Observed frame compares current-frame DINOv3 features with those of each recorded future frame. Observed frame vs.\ LiDAR compares current-frame DVGT-2 depth with LiDAR depth at each future horizon. Neither comparison applies ego-motion compensation. Avg is the mean over all eight horizons from 0.5 to 4\,s. Depth is evaluated within 2--80\,m.}
\label{app:tab:expert_quality}
\end{table}

\noindent
\textbf{Setup.}
\Cref{app:tab:expert_quality} extends the single-scene values of
\cref{fig:imagined_future} to all \texttt{navtest} scenes.
We evaluate the visual experts under the default inference setting with
three Euler steps.
As in planning, the model receives only the current and past observations.
The experts read their outputs from the future states at the last
Euler step.
The expert of DriveMoT-DINO predicts DINOv3~\cite{dinov3} patch features,
and the expert of DriveMoT-Depth predicts metric depth, for the eight future
frames from 0.5 to 4\,s.
Each output is compared with the recorded future frame at the same horizon.~Note that the observed-frame rows serve as a reference without prediction. They repeat the DINOv3 features or the DVGT-2 depth of the frame at $t_0$ for every horizon.
Cos is the cosine between the predicted and teacher patch features, averaged
over patches, which equals one minus the unweighted patch-wise cosine loss
of the semantic expert.
CKNNA~\cite{huh2024platonic} follows REPA~\cite{repa} with 10 nearest
neighbors and uses the mean of the normalized patch features of each frame.
For depth, AbsRel and $\delta_1$ compare the prediction with either
the DVGT-2 teacher~\cite{dvgt2} or LiDAR returns projected into the
front camera, without scale alignment.
Only the reference depth defines the valid pixels.
We exclude the 3.7\% of frames on which most DVGT-2 depth falls outside
2--80\,m, which changes the AbsRel of DriveMoT-Depth against LiDAR by less
than 0.001.

\noindent
\textbf{Results.}
DriveMoT-DINO reaches an average Cos of 0.938 and an average CKNNA of 0.837.
The observed frame gives 0.861 and 0.732, respectively.
The gap in Cos grows from 0.051 at 1\,s to 0.106 at 4\,s.
DriveMoT-Depth reaches an AbsRel of 0.124 against LiDAR at 1\,s, close to
the 0.106 of DVGT-2 on the recorded future frame.
Its AbsRel rises to 0.209 at 4\,s, whereas the observed frame gives 0.242 at
1\,s and 0.386 at 4\,s.
Both experts therefore predict the future observations better than
repeating the current frame.
Since the observed frame is not compensated for ego motion, this gap
includes the change of viewpoint as well as the motion of other agents.

\subsection{\texorpdfstring{Qualitative Results}{Qualitative Results}}

\begin{figure*}[tp]
  \centering
  \includegraphics[width=\textwidth]{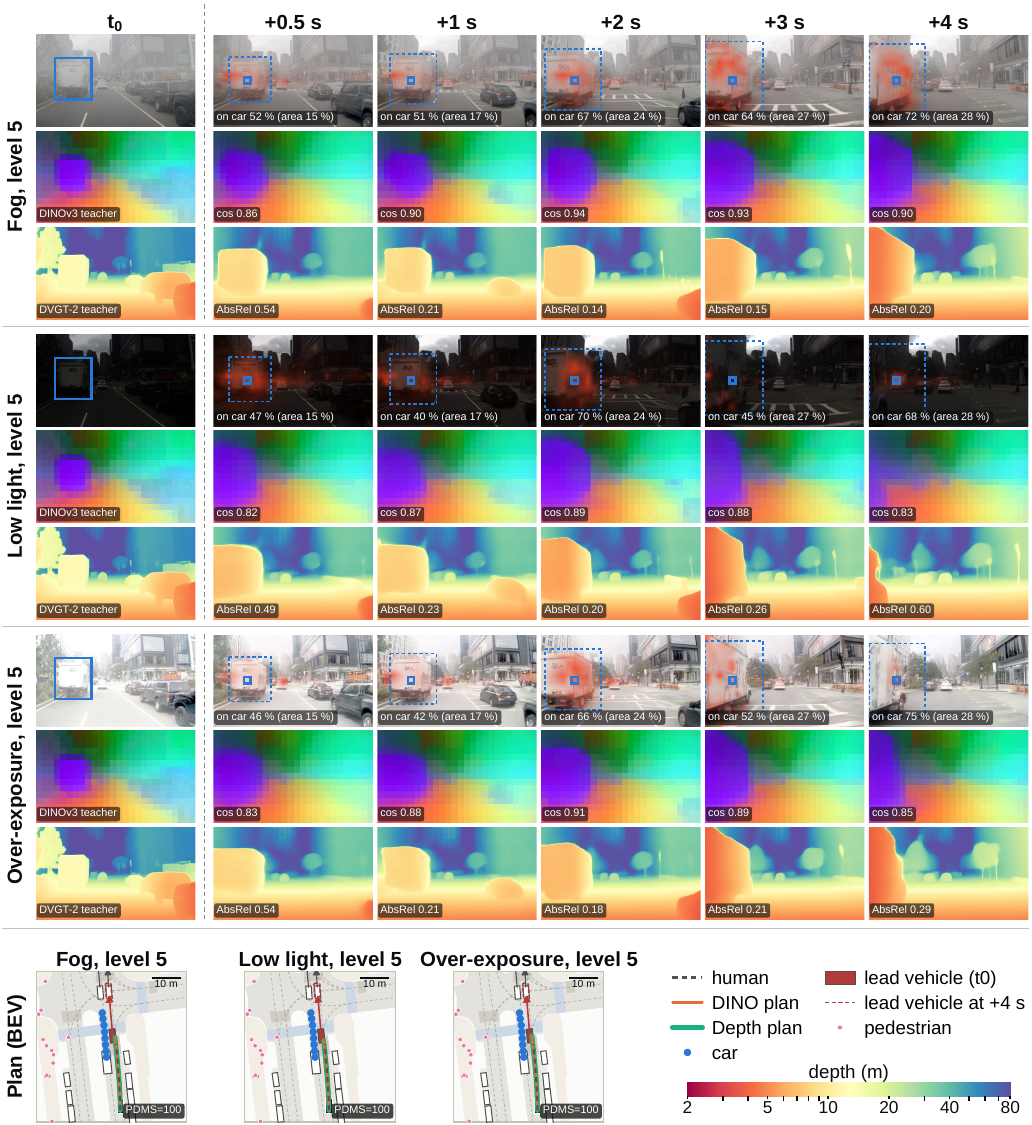}
  \caption{\textbf{Imagined futures under corrupted input.}
  One \texttt{navtest} scene with a box truck ahead of the ego vehicle,
  under fog, low light, and over-exposure at degradation level~5.
  Each block shows the panels of \cref{fig:imagined_future}, and the bottom
  row gives the plans of the three conditions over the map.
  The frame at $t_0$ is the corrupted input the models receive, while the
  teacher outputs, the token cosine, and the AbsRel use the clean data.
  The models are the DriveMoT-DINO and DriveMoT-Depth checkpoints of the
  robustness study in \cref{fig:corruption_robustness}.}
  \label{fig:degraded_future}
\end{figure*}

\noindent
\textbf{Imagined futures under corrupted input.}
\Cref{fig:degraded_future} shows the imagined future of one
\texttt{navtest} scene under fog, low light, and over-exposure at
degradation level~5, in the layout of \cref{fig:imagined_future}.
A box truck drives ahead of the ego vehicle in this scene.
Only the observed frames are corrupted, whereas the teacher outputs, the
token cosine, and the AbsRel use the clean data.
Under all three corruptions, the generated video keeps the truck and its
motion.
The register attention also remains on the truck at every horizon.
The token cosine to the clean DINOv3 teacher stays between 0.82 and
0.94, while the predicted depth still shows the truck.
The future states therefore retain the scene structure even when the
observed frames are strongly degraded.

\begin{figure*}[tp]
  \centering
  \includegraphics[width=\textwidth,height=7.55in,keepaspectratio]{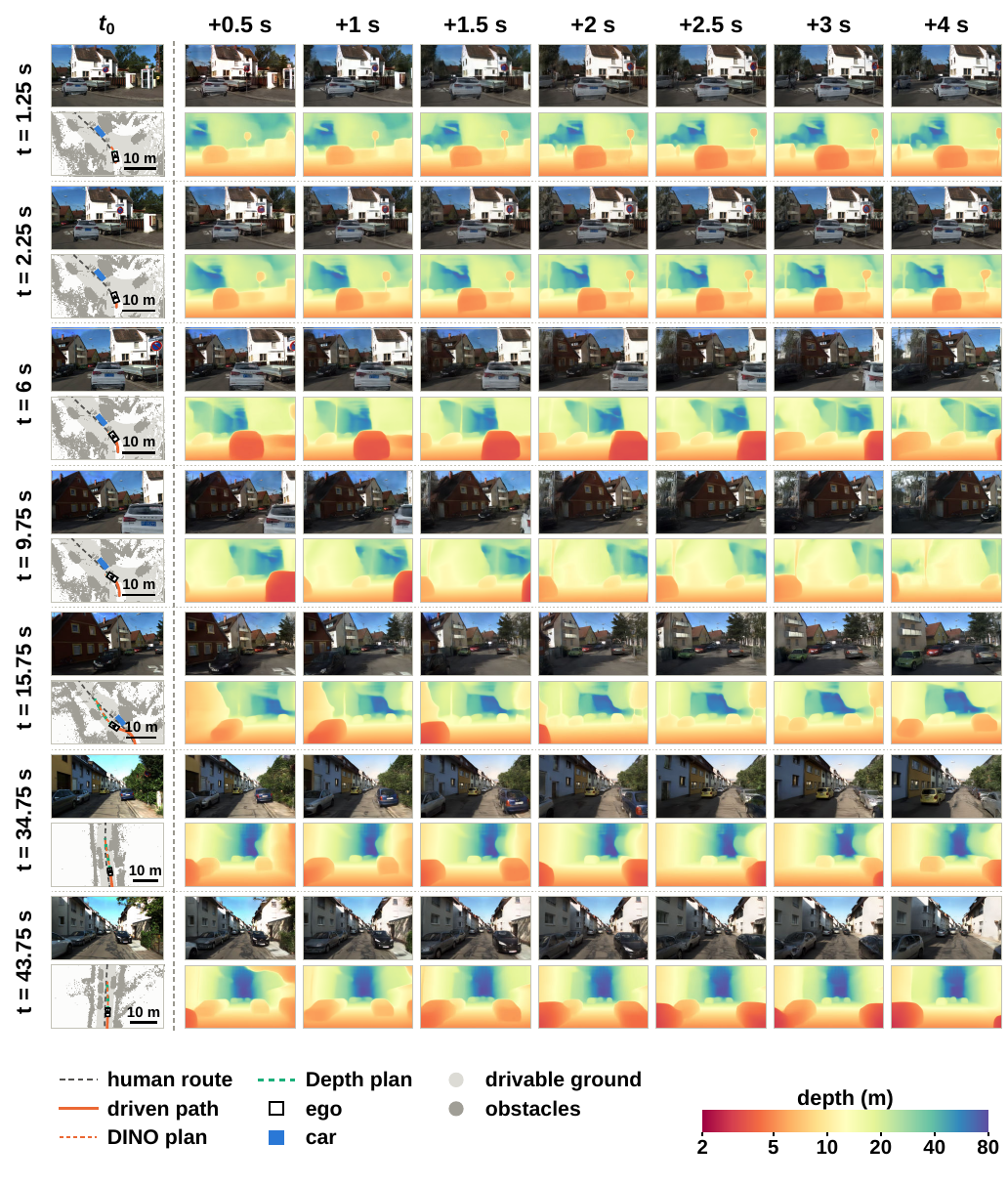}
  \caption{\textbf{Imagined futures along a closed-loop HUGSIM episode.}
  A KITTI-360 scenario in which a stopped vehicle is placed on the recorded
  route.
  Each block is one moment of the episode.
  Left: the observed front camera above the bird's-eye view, which shows the drivable
  ground, the reconstructed obstacles, the human route, the driven path, and
  the plans of both variants.
  Right: the future video and depth predicted by DriveMoT-Depth from the
  same observations, from $+0.5$ to $+4$\,s.
  The ego vehicle slows down behind the stopped vehicle, passes it on the
  left, and then follows the street to the end of the route.
  Best viewed zoomed in.}
  \label{fig:hugsim_future}
\end{figure*}

\noindent
\textbf{Closed-loop episodes in HUGSIM.}
\Cref{fig:hugsim_future} follows a KITTI-360 episode driven by
DriveMoT-DINO over time.
At seven moments, it shows the future video and depth predicted by
DriveMoT-Depth from the same observations.
In this scenario, a stopped vehicle is placed on the recorded route.
The ego vehicle slows down behind the stopped vehicle before passing it on
the left.
It then follows the street to the end of the route.
While the ego vehicle approaches, the predicted depth shows the stopped
vehicle as the nearest region ahead.
During the pass, this region moves toward the right image edge over the
future horizons.
Both variants are trained only on NAVSIM, whereas the observations are
rendered by the simulator.
The future depth of DriveMoT-Depth therefore tracks the obstacle
throughout the maneuver, although the simulated scenes lie outside the
training data.

\begin{figure*}[tp]
  \centering
  \includegraphics[width=\textwidth]{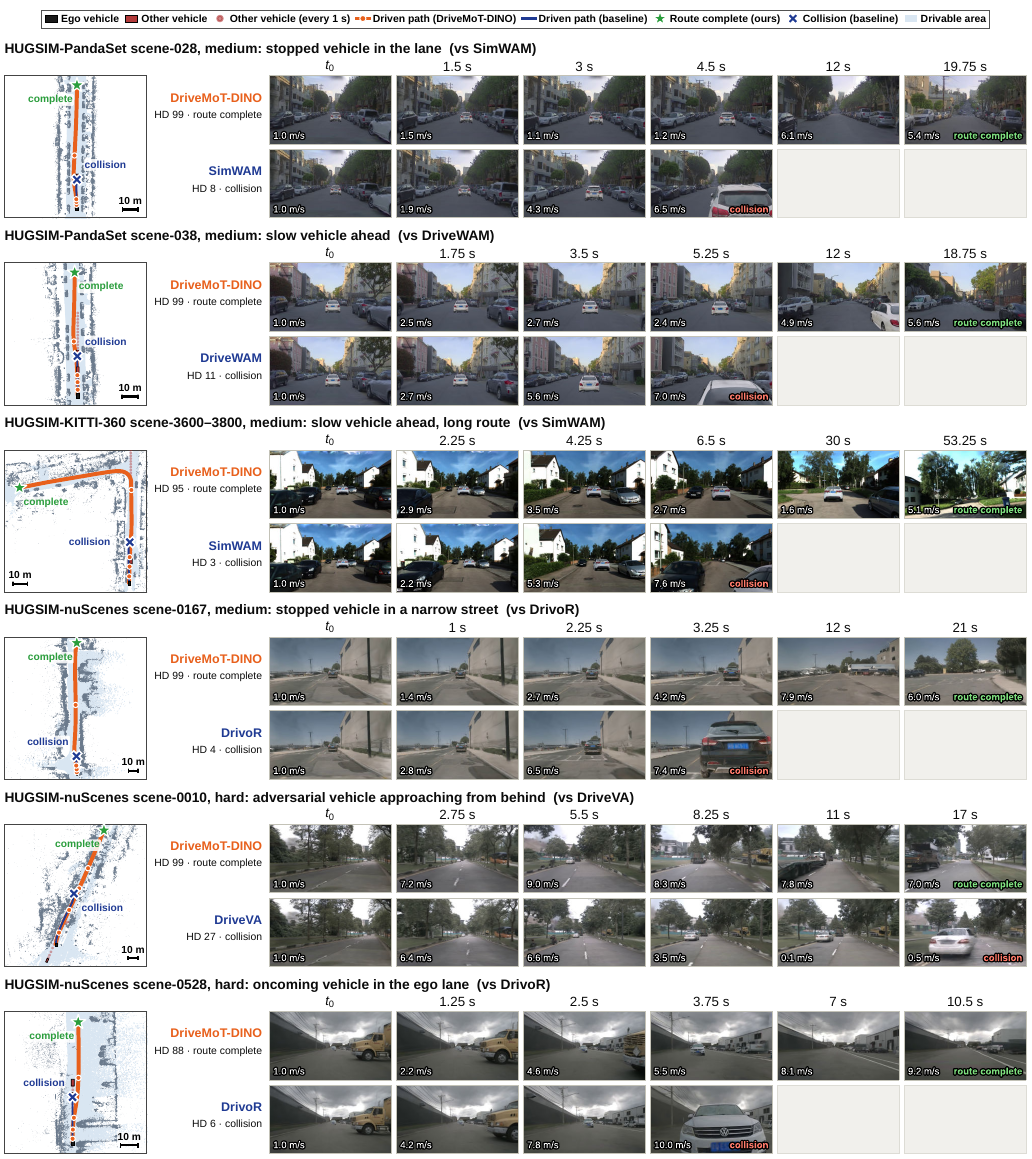}
  \caption{\textbf{Closed-loop episodes in HUGSIM.}
  Four medium and two hard scenarios of \cref{tab:hugsim} on which
  DriveMoT-DINO completes the route while a baseline collides.
  Left: the bird's-eye view of the drivable area with the reconstructed curbs
  and buildings. It also shows the driven paths of both methods, the other vehicles every
  second, the end of our route, and the baseline's collision.
  Right: the front camera at six time points, with the ego speed in each
  frame.
  Gray panels mark time points after the end of an episode.
  With a stopped or slow vehicle ahead, DriveMoT-DINO passes it at a safe
  distance or slows down and follows it. SimWAM, DriveWAM, and
  DrivoR instead keep accelerating, colliding within 7\,s.
  In the hard scenarios, DriveMoT-DINO stays ahead of the adversarial
  vehicle and steers around the oncoming vehicle. DriveVA, in contrast, stops and
  is hit, whereas DrivoR drives into the oncoming vehicle.}
  \label{fig:hugsim_episodes}
\end{figure*}

\noindent
\Cref{fig:hugsim_episodes} shows four medium and two hard scenarios of
\cref{tab:hugsim} in which DriveMoT-DINO completes the route while a
baseline collides.
The four medium scenarios contain a stopped or slow vehicle ahead.
In these scenarios, DriveMoT-DINO adapts to the other vehicle.
It passes the stopped vehicle at a safe distance, or it slows down and
follows the slow vehicle.
SimWAM, DriveWAM, and DrivoR instead keep accelerating until they collide.
The two hard scenarios contain an adversarial vehicle approaching from
behind, or an oncoming vehicle in the ego lane.
In the first, DriveMoT-DINO stays ahead of the adversarial vehicle,
whereas DriveVA stops and is hit.
In the second, DriveMoT-DINO steers around the oncoming vehicle, whereas
DrivoR drives into it.
These episodes illustrate the higher medium scores of DriveMoT-DINO in
\cref{tab:hugsim}, since this level requires reacting to the motion of
other vehicles.

\clearpage

\clearpage

\clearpage

\end{document}